\documentclass[journal]{new-aiaa}

\usepackage[utf8]{inputenc}
\usepackage[T1]{fontenc}
\usepackage{textcomp}
\usepackage{amsmath}\usepackage{amssymb}
\usepackage{tikz}
\usepackage{pgfplots}
\usetikzlibrary{pgfplots.groupplots}
\usetikzlibrary{arrows.meta, positioning, calc, backgrounds, patterns, shapes.geometric, fit}
\usepackage{graphicx}
\usepackage{amsmath}
\usepackage[version=4]{mhchem}
\usepackage{siunitx}
\usepackage{algorithmicx}
\usepackage{algpseudocode}
\usepackage{algorithm}
\usepackage{longtable,tabularx}
\usepackage{booktabs}
\usepackage{colortbl}
\usepackage{datatool}
\usepackage{bookmark} % PDF bookmarks without the .out file (an interrupted build can leave it cut off)
\usepackage[T1]{fontenc}
\usepackage{amsmath,amssymb,bm}
\usepackage{tikz}
\usepackage{pgfplots}
\pgfplotsset{compat=1.18}
\usetikzlibrary{arrows.meta,positioning,fit,backgrounds,calc,shapes.geometric,
  decorations.pathreplacing,matrix}
\usepgfplotslibrary{groupplots,fillbetween}

\definecolor{cblue}{HTML}{2A78D6}
\definecolor{corange}{HTML}{EB6834}
\definecolor{caqua}{HTML}{1BAF7A}
\definecolor{cyellow}{HTML}{EDA100}
\definecolor{cviolet}{HTML}{6250D6}
\definecolor{ink}{HTML}{0B0B0B}
\definecolor{ink2}{HTML}{52514E}
\definecolor{rule}{HTML}{D9D8D3}
\definecolor{wash}{HTML}{F3F2EE}
\definecolor{bluewash}{HTML}{E3EEFB}
\definecolor{orangewash}{HTML}{FCE8DF}
\definecolor{aquawash}{HTML}{DDF3EA}

\pgfplotsset{
  v2/.style={
    width=6cm, height=4.2cm, axis lines=left, tick align=outside,
    every axis plot/.append style={line width=1pt},
    grid=major, grid style={rule, line width=0.3pt},
    tick label style={font=\scriptsize, ink2}, label style={font=\small},
    title style={font=\small\bfseries}, legend style={font=\scriptsize, draw=none,
      fill=none}, legend cell align=left, axis line style={ink2},
    scaled ticks=false, tick label style={/pgf/number format/fixed},
  },
}
\tikzset{
  >={Stealth[length=5pt]},
  box/.style={draw=ink2, rounded corners=2pt, fill=white, align=center,
    font=\small, inner sep=4pt, minimum height=8mm},
  model/.style={box, fill=bluewash, draw=cblue, line width=0.8pt},
  dat/.style={box, fill=wash},
  result/.style={box, fill=aquawash, draw=caqua},
  op/.style={box, fill=orangewash, draw=corange},
  note/.style={font=\scriptsize, ink2, align=center},
  flow/.style={->, ink2, line width=0.7pt},
  tok/.style={draw=ink2, fill=white, minimum width=5mm, minimum height=5mm,
    inner sep=1pt, font=\scriptsize},
}

\newif\ifprerenderedfigures \prerenderedfigurestrue

\newif\ifvfourfigures \vfourfigurestrue

\title{Generative Aircraft Trajectory Prediction with Flow Matching Conditioned on Air Traffic Control Transcription}

\newif\ifarxivauthors
\arxivauthorstrue 

\ifarxivauthors

\author{Alex~Zongo\textsuperscript{1}, Mathurin~Petit\textsuperscript{2},
Louis~Brusset\textsuperscript{3}, Jordan~Kam\textsuperscript{4},\\[0.25em]
Emir~Torun\textsuperscript{5}, Mahyar~Ghazanfari\textsuperscript{1},
Seokbin~Yoon\textsuperscript{1},\\[0.25em]
Nathan~McNaughton\textsuperscript{6}, Alexandre~Bayen\textsuperscript{6},
and Peng~Wei\textsuperscript{1}}
\affil{\textsuperscript{1}George Washington University, Washington, DC 20052, USA\\
\textsuperscript{2}\'{E}cole Polytechnique, Palaiseau, 91128, France\\
\textsuperscript{3}Mines Paris -- PSL University, Paris, 75006, France\\
\textsuperscript{4}California Institute of Technology, Pasadena, CA 91125, USA\\
\textsuperscript{5}Technische Universit\"at Berlin, Berlin, 10623, Germany\\
\textsuperscript{6}University of California, Berkeley, CA 94720, USA}
\else
\author{Alex Zongo\footnote{Ph.D. Student, Department of Mechanical and Aerospace Engineering, George Washington University, AIAA Student Member.}}
\affil{George Washington University, Washington, DC 20052, USA}

\author{Mathurin Petit\footnote{Graduate Student, \'Ecole Polytechnique.}}
\affil{\'{E}cole Polytechnique, Palaiseau, 91128, France}

\author{Louis Brusset\footnote{Graduate Student, Mines Paris -- PSL University.}}
\affil{Mines Paris -- PSL University, Paris, 75006, France}

\author{Jordan Kam\footnote{Ph.D. Student, Department of Aerospace Engineering, California Institute of Technology, AIAA Student Member.}}
\affil{California Institute of Technology, Pasadena, CA 91125, USA}

\author{Emir Torun\footnote{Undergraduate Student, Technische Universit\"at Berlin.}}
\affil{Technische Universit\"at Berlin, Berlin, 10623, Germany}

\author{Mahyar Ghazanfari\footnote{Ph.D. Student, Department of Mechanical and Aerospace Engineering, George Washington University, AIAA Student Member.} and Seokbin Yoon\footnote{Ph.D. Student, Department of Computer Science, George Washington University, AIAA Student Member.}}
\affil{George Washington University, Washington, DC 20052, USA}

\author{Nathan McNaughton\footnote{Ph.D. Student, Department of Electrical Engineering and Computer Sciences, University of California, Berkeley.} and Alexandre Bayen\footnote{Professor, Department of Electrical Engineering and Computer Sciences, University of California, Berkeley.}}
\affil{University of California, Berkeley, CA 94720, USA}

\author{Peng Wei\footnote{Professor, Department of Mechanical and Aerospace Engineering, George Washington University, AIAA Associate Fellow.}}
\affil{George Washington University, Washington, DC 20052, USA}
\fi

\begin{document}

\maketitle

% abstract
\begin{abstract}

Air traffic control (ATC) advisories often determine how an aircraft maneuvers. 
In this work, we study whether generative aircraft trajectory prediction can be improved by conditioning on ATC transcripts obtained via automatic speech recognition, whose errors can obscure both the maneuver advisory and the aircraft identity. 
Our framework predicts an aircraft's next 60 seconds of trajectory from its past 30 seconds of Automatic Dependent Surveillance-Broadcast (ADS-B) data and an imperfect transcript. First, a semantic belief model estimates a distribution over structured instruction representations, describing whether the transcript concerns the aircraft and what maneuver it advises. 
Second, a model trained with flow matching generates future trajectories conditioned on each sampled representation. 
The framework thus accounts for uncertainties in both the transcript interpretation and the aircraft's response. 
On synthetic transcripts paired with recorded trajectories, it reduces the horizontal energy score, a measure of distributional prediction error, by 33\% relative to an equivalent ADS-B-only model, and by 68\% when the transcript contains a maneuver advisory for the aircraft. 
On real ATC communications, the reduction is 18\% on heading, altitude, and speed advisories, but the ADS-B-only model remains more accurate over all communications. 
These results show the benefit of integrating ATC transcription and its semantic uncertainty into trajectory prediction, and the need to first determine whether a communication is relevant to the aircraft trajectory prediction.

\end{abstract}

% nomenclature
% \section*{Nomenclature}

% \noindent(Nomenclature entries should have the units identified)

% {\renewcommand\arraystretch{1.0}
% \noindent\begin{longtable*}{@{}l @{\quad=\quad} l@{}}
% $A$  & amplitude of oscillation \\
% $a$ &    cylinder diameter \\
% $C_p$& pressure coefficient \\
% $Cx$ & force coefficient in the \textit{x} direction \\
% $Cy$ & force coefficient in the \textit{y} direction \\
% c   & chord \\
% d$t$ & time step \\
% $Fx$ & $X$ component of the resultant pressure force acting on the vehicle \\
% $Fy$ & $Y$ component of the resultant pressure force acting on the vehicle \\
% $f, g$   & generic functions \\
% $h$  & height \\
% $i$  & time index during navigation \\
% $j$  & waypoint index \\
% $K$  & trailing-edge (TE) nondimensional angular deflection rate\\
% $\Theta$ & boundary-layer momentum thickness\\
% $\rho$ & density\\
% \multicolumn{2}{@{}l}{Subscripts}\\
% cg & center of gravity\\
% $G$ & generator body\\
% iso	& waypoint index
% \end{longtable*}}

% \addtocounter{table}{-1}

% introduction
\section{Introduction}
\label{sec:intro}

Flight trajectory prediction is critical for air traffic controllers to assess how traffic will evolve and perform conflict detection. 
Learning-based trajectory prediction models have been designed and trained on aircraft tracking data such as Automatic Dependent Surveillance-Broadcast (ADS-B)~\cite{shi2018lstm, guo2024flightbertpp, Jun_datadrivenProbTrajLearning}. 
Recently, generative models such as diffusion and flow matching have shown promising results for aircraft trajectory prediction and generation~\cite{seokbinditsgcontextawareairtraffic, aiwei_flightgen, petit2026flowatcaircrafttrajectoryprediction, figuet2026flow}. 
Motivated by the fact that (1) generative artificial intelligence (GenAI) models are extremely powerful to handle multi-modal inputs, and (2) air traffic control (ATC) advisories often determine how an aircraft maneuvers, we investigate if the trajectory prediction can be improved using both ADS-B tracking data and ATC transcription. 

ATC advisory transcripts are obtained through automatic speech recognition (ASR). 
However, the existing state-of-the-art ASR models specialized for ATC often introduce speech-to-text transcription errors, which can obscure both the maneuver advisory and the aircraft identity (callsign). 
These errors can introduce uncertainty into understanding the ATC advisory and, in turn, into the trajectory prediction model.
We refer to the uncertainty during ATC transcription process as \emph{semantic uncertainty}. 
For example, an ATC transcript that gives a descent advisory (altitude clearance) but misses its target altitude value may be understood as one of several possible altitude targets. 
Even when the transmission is accurately transcribed, the aircraft can still fly several possible future trajectories. 
Response timing, aircraft performance, operating conditions, and subsequent ATC instructions that are hidden at prediction time all contribute to this additional uncertainty. 
We refer to this second type of uncertainty as \emph{conditional motion uncertainty}.
A trajectory distribution conditioned on one selected ATC instruction describes this second source of uncertainty.

There are two ways to condition on ATC transcription when performing generative trajectory prediction. We can condition on an extracted instruction from an ambiguous ATC transcript from an ASR model, or directly on the transcript, as discussed in Section \ref{sec:related}. 
Direct conditioning (the latter one) can represent uncertainty implicitly in the trajectory distribution. 
An explicit semantic representation (the former one) offers a different modeling framework and much-needed benefits. In this way, a distribution over the semantic understanding of ATC transcripts can be supervised and evaluated separately from the conditional motion prediction. 
Thus, we can evaluate two sources of uncertainty independently.
This framework also permits a controlled comparison between selecting the most probable semantic meaning and retaining alternatives while using the same trajectory model. 

To address this challenge, we develop a probabilistic generative aircraft trajectory prediction framework that predicts an aircraft’s next 60 seconds of trajectory from its past 30 seconds of ADS-B tracking history and an imperfect ATC communication transcript from an ASR model. 
Our framework integrates two components. First, we design a structured ATC instruction representation to record whether an ATC radio communication mentions the corresponding aircraft whose trajectory is being predicted, and any lateral, vertical, or speed advisory provided to this aircraft. 
A \emph{semantic belief model} (SBM) estimates a distribution over this instruction representation given the ATC transcript produced by ASR, the ASR confidence values, and aircraft information context that includes past trajectory.
Second, a trajectory prediction model trained with flow matching then generates future trajectories conditioned on each sampled SBM semantic representation. Averaging these conditional distributions over the semantic belief gives the composed prediction.
This integrated framework accounts for the above two uncertainties from interpreting the ATC transcript (semantic uncertainty) and variation in the aircraft's response (conditional motion uncertainty). 
We train the models using recorded ADS-B trajectories paired with synthetic ATC communication transcripts and transcript corruptions informed by measured ASR errors.  
Beyond these synthetic settings, we also validate the performance of the proposed trajectory prediction framework on real-world controller radio transmissions paired with ADS-B data. 

Our contributions are fourfold: 
\begin{enumerate}
  \item A multimodal generative aircraft trajectory prediction framework with flow matching conditioned on ATC transcription; 
  \item A formulation that distinguishes ATC advisory semantic uncertainty from conditional aircraft motion uncertainty;
  % through an explicit probabilistic instruction representation, allowing instruction understanding and motion prediction;
  \item A novel technique of composing the semantic belief of ATC instruction understanding and a flow matching-based generative trajectory prediction via the sampling procedure;
  % that composes the semantic belief over ATC instruction interpretations with a flow matching-based generative trajectory predictor, propagating alternative interpretations into the predicted trajectory distribution;
  \item A comprehensive evaluation and ablation studies of this framework on both synthetic and real-world data of ADS-B tracking paired with ATC transcripts.
\end{enumerate}
An interactive demonstration and a link to the code repository
are available on the project page.\footnote{\url{https://alexzongo.com/publication/atc-trajectory-prediction}}

The remainder of this paper is organized as follows. Section~\ref{sec:related} reviews the related work.
Section~\ref{sec:formulation} defines the inputs, representation, and prediction objective. Section~\ref{sec:method} describes the models and trajectory prediction framework.
Sections~\ref{sec:setup} and~\ref{sec:results} present the experimental setup, results, and limitations. Section~\ref{sec:conclusion} concludes this paper.

% related works
\section{Related Work}
\label{sec:related}

\paragraph{Trajectory prediction and generation.}
We refer to models that use only ADS-B data for prediction as surveillance-based. 
Therefore, surveillance-based predictors learn how aircraft motion evolves from observed trajectories.
Recurrent models use sequential observations to predict future aircraft states \cite{shi2018lstm}. FlightBERT++ goes further and predicts multiple future time steps through a non-autoregressive encoder--decoder \cite{guo2024flightbertpp}.
Such models learn recurring motion patterns, including transitions that can help anticipate likely maneuvers.
MAIFormer extends this modeling to multiple aircraft through attention mechanisms that capture individual motion patterns and interactions among aircraft \cite{yoon2026maiformer}. 
Probabilistic approaches additionally represent variation among possible future trajectories.
\citet{barratt_probabilistic} learn probabilistic trajectory models from historical aircraft tracks, and \citet{prutsch2026ascenttransformerbasedaircrafttrajectory} with ASCENT uses a query-based decoder to predict multiple candidate trajectories.

Diffusion models have also been developed for controllable generation of aircraft trajectories and traffic scenes. 
\citet{aiwei_flightgen} with FlightGen conditions trajectory generation on a prescribed airway and uses a two-stage diffusion process to incorporate waypoint and physical constraints.
\citet{seokbinditsgcontextawareairtraffic} with DiTSG jointly generates trajectories for multiple aircraft using diffusion transformers conditioned on aircraft-specific required times of arrival. 
These methods address the generation of plausible trajectories or traffic scenes under specified conditions. 
For predictions from observed motion, \citet{yoon2026maifuser} with MAIFuser use a diffusion model to jointly predict the trajectories of multiple aircraft, and guide the sampling toward safe separation. \citet{petit2026flowatcaircrafttrajectoryprediction} through FlowATC formulate trajectory prediction as completion of a partially observed sequence of aircraft states, using flow matching to generate future trajectories conditioned on ADS-B history. 
Similarly, \citet{figuet2026flow} use conditional flow matching to generate ensembles of future aircraft trajectories over a fixed time horizon.

These studies demonstrate how learned models can represent aircraft motion and its variability under different conditioning inputs. 
ATC voice communication provides additional evidence about requested maneuvers that may not yet be visible in aircraft tracking data, i.e., ADS-B. 
Using this evidence for prediction requires accounting for uncertainty in the transcribed instruction or advisory and the identity of its recipient (aircraft callsign). 

\paragraph{Trajectory prediction informed by ATC voice communication.}
The value of ATC advisories and instructions is demonstrated by the spoken instruction-aware flight trajectory prediction framework proposed by \citet{guo2024integrating}.
Their three-stage training procedure learns trajectory representations and intent-oriented instruction embeddings before combining the two modalities for trajectory prediction.
This fusion improves prediction on recorded ATC data and shows that ATC instruction complements motion history.
\citet{brusset2026v2tatcjointvoicetrajectoryembedding}, through V2TATC, reiterate this relationship between the two modalities through a shared embedding of voice communications and aircraft trajectories, supporting retrieval in either direction.
In non-towered airspace, \citet{sangeetha2026languageconditioningimprovesaccuracy} use speech recognition and a language model to identify aircraft and extract discrete intent labels from pilot radio calls.
The extracted intent and observed motion then condition a Gaussian mixture over the aircraft's goal.

These studies connect ATC communication to aircraft trajectory through instruction embeddings, shared representations, or extracted intent labels.
Our study examines an explicit probabilistic interface between ATC instruction understanding and trajectory prediction.
The proposed semantic belief model assigns probabilities to structured instruction representations.
The conditional trajectory predictor then represents the motion uncertainty associated with each representation.
This separation allows us to evaluate semantic uncertainty directly on synthetic data with known labels and examine how it propagates into trajectory prediction.

\paragraph{ATC speech recognition and semantic extraction.}
ATC speech corpora provide recordings and sometimes transcripts for developing and evaluating recognition systems for aviation communications.
The Air Traffic Control Complete corpus (ATCC) contains approximately $70$ hours of controller--pilot transmissions from three US airports and is distributed under license by the Linguistic Data Consortium \cite{godfrey1994atc0}. 
ATCOSIM \cite{hofbauer2008atcosim} provides freely available speech collected in ATC simulations, while ATCO2 \cite{zuluagagomez2023atco2corpuslargescaledataset} includes operational recordings with manual and automatic (machine) transcriptions and a freely accessible one-hour evaluation subset. 
These resources differ in recording conditions, geographical regions, annotation coverage, and access arrangements, providing complementary settings for studying ATC speech recognition. 

Building on ATC speech data, specialized ASR models adapt general speech recognition systems to aviation vocabulary and radio noise conditions. 
Whisper-ATC is an open-source model that fine-tunes Whisper \cite{radford2023whisper} on ATC datasets \cite{vandoorn2024whisperatc}.
Its reported word error rates range from $1.17\%$ to $3.88\%$ on ATCOSIM data, which it was trained on. 
On ATCO2, the same model reports a word error rate of $13.5\%$, showing that transcription errors remain even after adaptation to ATC speech \cite{vandoorn2024whisperatc}. 
\citet{su2026americanatc} also investigate adapting Whisper to US ATC recordings through a data-efficient fine-tuning pipeline. 
Archer's ZEE system combines ATC speech recognition with speaker identification, command extraction, and information about the surrounding airspace \cite{archer2026zeedecoding}. 
These efforts extend the use of speech recognition to operational ATC communications. 
However, errors in the resulting transcripts affect how a prediction model interprets the requested maneuver or ATC advisory and identifies its recipient. 

Word recognition accuracy alone does not establish whether an ATC advisory or instruction has been correctly interpreted (transcribed). 
Using an ATC speech recognition and ATC command extraction pipeline, \citet{helmke2021measuring} report word error rates of $2.3\%$ and $5.1\%$ on real recordings from Prague and Vienna, with $96.5\%$ and $89.9\%$ of reference commands correctly recovered, respectively. 
These results support assessing whether the intended aircraft, maneuver, and target value are correctly recovered, in addition to measuring word errors.
Confidence estimates can help flag potentially incorrect words. 
\citet{aggarwal2025whisperconfidence} train a model that uses speech recordings and their automatically generated transcripts to estimate whether each recognized word is correct.
On English Common Voice recordings \cite{ardila2020commonvoice}, their estimates distinguish correct from incorrect words more effectively (AUC-ROC of $0.944$) than scores derived directly from the recognizer's output probabilities ($0.862$).
This provides evidence that confidence estimates can help assess transcription reliability, although their effectiveness on ATC recordings requires separate evaluation.
For trajectory prediction, uncertainty about a callsign, an ATC maneuver advisory, and target values it may contain can leave several plausible interpretations of the same transcript.
Our framework represents these alternatives explicitly and propagates their uncertainty into the predicted trajectory distribution.

% problem formulation
\section{Problem Formulation and Preliminaries}
\label{sec:formulation}

\subsection{Trajectory prediction from surveillance and ATC transcripts}
\label{sec:setting}
\label{sec:problem}

We consider a ground-based system that predicts the future trajectory of a specified aircraft from its recent surveillance history and the transcript of one ATC radio transmission.
We further assume that the system has direct access to live ATC feeds over an airspace sector via a speech recognition model. 
Because the feeds do not isolate aircraft in traffic, a voice communication may remain ambiguous as to whom it is addressed, given multiple aircraft fly over the designated sector and on the same radio frequency.
Besides, the transmission may convey a maneuver instruction or not for the target aircraft.
The aircraft being predicted is therefore known, while the recipient and instruction content of the transmission may be uncertain.

Let $t_0$ denote the prediction origin, i.e., the time at which the prediction is made.
Let that also be the time at which an ATC advisory comes in, if available.
The surveillance input $X$ contains the preceding $30$\,s of ADS-B history sampled at $1$\,Hz, the current aircraft state at time $t_0$, the aircraft properties describing wake category and engine type, and the known callsign.
The transcript input is $O=((w_\ell,\kappa_\ell))_{\ell=1}^{L}$, where $w_\ell$ is a transcript token and $\kappa_\ell\in[0,1]$ is its associated ASR confidence input.
These confidence values indicate transcription reliability. However, they are not assumed to be calibrated probabilities of correct recognition.
Section~\ref{sec:setup} describes how these are obtained or constructed for each dataset, especially for training.

All surveillance observations used as input occur at or before $t_0$, and the completed ATC transcript is assumed available at $t_0$.
After transcription, each radio communication is interpreted separately, without combining it with preceding clearances or subsequent readbacks. 
The transmission timestamp is not an input given that we set every prediction at the end of the most recent ATC communication. 
Thus, ASR processing latency is outside the present formulation. 

Let $p_k\in\mathbb R^3$ denote position relative to the aircraft's position at $t_0$, evaluated at $t_0+k\Delta t$, with $\Delta t=1$\,s and $p_0=0$.
Positions are expressed in a local frame fixed at $t_0$, whose horizontal axes are aligned with and perpendicular to the current ground track, with the third axis representing altitude.
The prediction target is $Y = (p_1, \ldots, p_{60}) \in \mathbb{R}^{60\times 3}$.
We call the full 60\,s window the prediction horizon, and the time $k\Delta t$ from $t_0$ to a predicted position $p_k$ its lead time.
We seek to estimate
\begin{equation}
  p(Y\mid O,X),
  \label{eq:objective}
\end{equation}
the distribution of the aircraft's future trajectory over the next $60$\,s.
Variation in this distribution includes response delays, differences in maneuver execution, and events occurring after $t_0$, such as subsequent instructions.

\subsection{Structured instructions and predictive uncertainty}
\label{sec:interpretation}
\label{sec:uncertainty}

We represent the ATC advisory content as an instruction relevant to the target aircraft using four categorical \emph{semantic fields}.
Let $\mathcal A_{\mathrm{st}}$ denote the set of transmission statuses, and let $\mathcal A_{\mathrm{lat}}$, $\mathcal A_{\mathrm{ver}}$, and $\mathcal A_{\mathrm{spd}}$ denote the sets of lateral, vertical, and speed instructions.
The joint representation is
\begin{equation}
  Z=(z_{\mathrm{st}},z_{\mathrm{lat}},z_{\mathrm{ver}},z_{\mathrm{spd}})
  \in\mathcal Z
  =\mathcal A_{\mathrm{st}}\times\mathcal A_{\mathrm{lat}}
  \times\mathcal A_{\mathrm{ver}}\times\mathcal A_{\mathrm{spd}}.
  \label{eq:interpretation_formulation}
\end{equation}
The four sets contain $3$, $146$, $106$, and $112$ values, respectively as detailed in Table~\ref{tab:slots}.

The \emph{transmission status} distinguishes an \emph{own-aircraft motion instruction}, an \emph{own-aircraft transmission without a motion instruction}, and an \emph{other-aircraft transmission} (therefore $3$ options), all relative to the aircraft being predicted.
Each of the three \emph{motion fields} specifies a direction and a discretized instructed value, or one of two special values. 
See Table~\ref{tab:slots} for details.
\texttt{None}, denoted $\varnothing$, indicates that the transmission contains no represented instruction for that field.
\texttt{Maintain} specifies an explicit request to preserve the current state of the aircraft.
However, an absent instruction does not imply that the aircraft maintains its current motion.
For example, an aircraft may continue a previously instructed turn or climb after receiving a frequency handoff.

\begin{table}[t]
\centering
\caption{Semantic fields defining the instruction space $\mathcal Z$. Each motion field contains a direction--target pair or one of the special values $\varnothing$ (no represented instruction) and \texttt{Maintain} (an explicit request to keep the present value). The last column gives the number of categorical values. For motion fields, this is twice the number of targets, plus the two special values.}
\label{tab:slots}
\footnotesize
\begin{tabular}{@{}p{0.14\linewidth}p{0.13\linewidth}p{0.24\linewidth}p{0.24\linewidth}r@{}}
\toprule
Semantic field & Directions & Targets or status values & Example & Count \\
\midrule
status $z_{\mathrm{st}}$ & -- & \emph{own-aircraft} motion instruction, \emph{own-aircraft} transmission without a motion instruction, \emph{other-aircraft} transmission & \emph{contact Oakland Center} & 3 \\
lateral $z_{\mathrm{lat}}$ & left, right & headings $5^\circ,10^\circ,\dots,360^\circ$ & \emph{turn left heading 270} & $2\times72+2=146$ \\
vertical $z_{\mathrm{ver}}$ & climb, descend & 1{,}000 to 52{,}000\,ft, every 1{,}000\,ft & \emph{descend and maintain 5,000} & $2\times52+2=106$ \\
speed $z_{\mathrm{spd}}$ & increase, reduce & 60 to 600\,kt, every 10\,kt & \emph{reduce speed to 210} & $2\times55+2=112$ \\
\bottomrule
\end{tabular}
\par\smallskip
\parbox{0.95\linewidth}{\footnotesize Altitudes are pressure altitudes. Speed targets are compared with ground speed, which ADS-B reports, as an approximation to commanded airspeed.}
\end{table}

Using the representation defined in \eqref{eq:interpretation_formulation}, we can separate two sources of predictive uncertainty.
First, \emph{semantic uncertainty} concerns the transmission's recipient and instruction content.
For example, if ASR preserves ``descend and maintain'' but loses the altitude value, several vertical instruction representations remain plausible.
Second, \emph{conditional motion uncertainty} concerns the future trajectory given $X$ and $Z$.
Even with the altitude instruction known, the response delay and descent profile can vary.

Let $q(Z\mid O, X)$ denote the semantic belief.
For transmissions within the represented instruction class defined by \eqref{eq:interpretation_formulation}, we assume that $X$ and $Z$ retain the information from $O$ needed for motion prediction,
\begin{equation}
  p(Y\mid O,X,Z)=p(Y\mid X,Z).
  \label{eq:semantic_sufficiency}
\end{equation}

Under this modeling assumption, marginalizing over the instruction representation $Z$ gives
\begin{equation}
  p(Y\mid O,X)=\sum_{Z\in\mathcal Z}
  \underbrace{q(Z\mid O,X)}_{\text{semantic belief}}
  \underbrace{p(Y\mid X,Z)}_{\text{conditional motion}}.
  \label{eq:factorization}
\end{equation}
The surveillance history in $X$ enters both factors, providing context for an input ATC transcript interpretation and the initial motion state for trajectory prediction.
Section~\ref{sec:method} introduces learned approximations to these factors and combines them by sampling.

\paragraph{Scope of the semantic representation.}
\label{sec:assumptions}

Given \eqref{eq:interpretation_formulation}, the semantic representation covers transmissions from which explicit motion instructions can be extracted.
Therefore, route, conditional, and procedure instructions are outside this vocabulary, limiting the transcript information that can pass explicitly to the trajectory predictor.
% For synthetic data, $Z^\star$ denotes the \emph{semantic label} assigned to the constructed clean transcript before corruption.
% Its maneuver targets are derived from recorded future motion using ground track, pressure altitude, and ground speed.
% These quantities approximate the heading, altitude, and airspeed targets used in operational instructions.
% The labels supervise interpretation of the constructed transcripts; they do not establish which instructions were actually issued during the recorded flights.
% Section~\ref{sec:setup} describes this construction.

\subsection{Compact trajectory representation using PCA}
\label{sec:pca-preliminaries}

We model future aircraft motion through interval-average velocities, which describe changes in the aircraft's motion while retaining a direct mapping to future positions.
Defining $v_k=(p_k-p_{k-1})/\Delta t$, at prediction time step $k$, we can reconstruct the position $p_k$ exactly as,
\begin{equation}
  p_k=\Delta t\sum_{j=1}^{k}v_j,\qquad k=1,\ldots,60.
  \label{eq:position_reconstruction}
\end{equation}
Subtracting the current-velocity baseline $v_{\mathrm{base}}=(g_0,0,\dot h_0)$ from $v_k$, we obtain residual velocities $R_k=v_k-v_{\mathrm{base}}$.
Here $g_0$ is the current ground speed and $\dot h_0$ is the current vertical rate.
The zero cross-track component follows from aligning the local frame with the current ground track.

We use principal component analysis (PCA) to represent the residual velocity sequences $\{R_k\}_{k=1}^60$ through a compact set of coefficients. 
For each motion axis $a$ (along-track, cross-track, and vertical), we first scale the residual at prediction step $k$ by its training-data standard deviation $s_{k,a}$ and subtract the mean scaled residual $\mu_{k,a}$.
This normalization accounts for differences in variation across the prediction horizon. 
For example, cross-track residual velocities may vary little immediately after $t_0$ but become more dispersed as turns develop.

Secondly, let $\Phi_a\in\mathbb R^{60\times J_a}$ contain the fitted orthonormal principal components from training data for axis $a$. 
Furthermore, let $\Sigma_a\in\mathbb R^{J_a\times J_a}$ be diagonal, with the training standard deviations of the corresponding coefficients on its diagonal.
The normalized coefficients are
\begin{equation}
   c_a=\Sigma_a^{-1}\Phi_a^\top\bar R_a,
  \qquad
  \bar R_a=\left(\frac{R_{k,a}}{s_{k,a}}-\mu_{k,a}\right)_{k=1}^{60}.
  \label{eq:pca-encoding}
\end{equation}
We retain $(J_{\mathrm{along}}, J_{\mathrm{cross}}, J_{\mathrm{vertical}})=(6,4,8)$ components for the along-track, cross-track, and vertical axes, respectively. 
These principal components retain 99.5\%, 99.2\%, and 98.9\% of the scaled training variance, respectively.
We use these components as the basis for trajectory shapes. 
Concatenating the derived \emph{principal} coefficients gives $ c\in\mathbb R^{18}$, covering the whole prediction horizon instead of predicting $180$ velocity components (3 values per second for 60 s).
We formulate this overall encoding process from raw trajectory to the \emph{principal} coefficients as $c=E_X(Y)$, where $E_X:\mathbb R^{60\times3}\to\mathbb R^{18}$. 
This allows prediction to happen in a lower-dimensional space, which we refer to as coefficient space.

Decoding the predicted \emph{principal} coefficients $\tilde c$ reverses $E_X$ as follows
\begin{equation}
  \widehat R_{k,a}
  =s_{k,a}\left[\mu_{k,a}+(\Phi_a\Sigma_a\tilde c_a)_k\right].
  \label{eq:pca-decoding}
\end{equation}
Adding $v_{\mathrm{base}}$ and applying Eq.~\eqref{eq:position_reconstruction} recovers the predicted positions $\tilde p_k$ at all time step $k$.
We denote the decoding process by $\widehat Y=D_X(\tilde c) $, where $D_X:\mathbb R^{18}\to\mathbb R^{60\times3}$ depends on the current-motion baseline in $X$ and maps the prediction in coefficient space back to actual trajectory data.

Retaining a finite number of components introduces reconstruction errors, so $D_X(E_X(Y))\approx Y$.
This compact representation follows the use of PCA in generative motion prediction~\cite{jiangmotiondiffuser}. 
It captures temporal motion patterns in the training data, though it does not enforce aircraft dynamics or instruction compliance.

\subsection{Conditional flow matching in coefficient space}
\label{sec:cfm-preliminaries}

\begin{figure*}[tp]
  \centering
  \resizebox{\linewidth}{!}{\ifprerenderedfigures\includegraphics{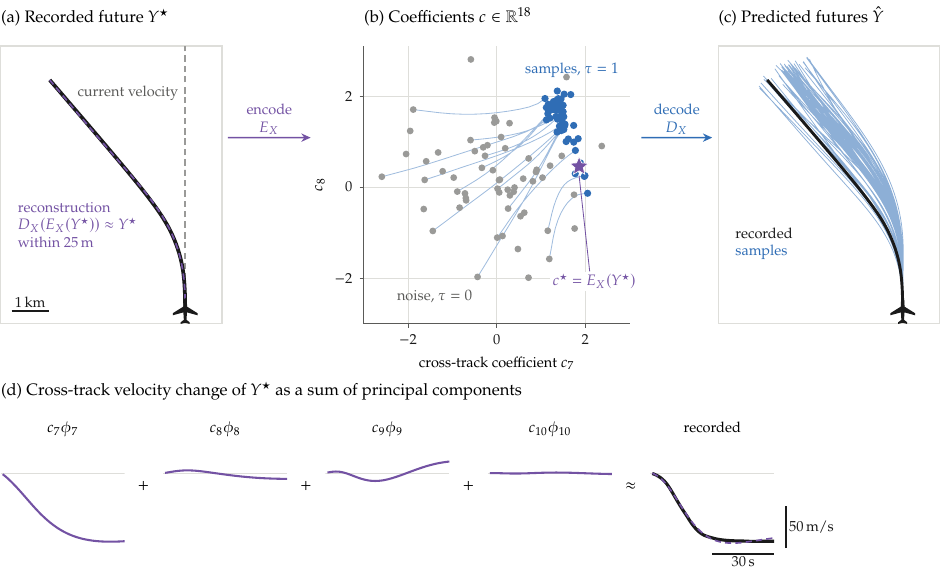}\else\input{figures/fig_pca_v4}\fi}
  \caption{Trajectory encoding and generation. The encoder $E_X$ maps a recorded future to 18 coefficients; the conditional flow transforms noise into coefficient samples, and $D_X$ reconstructs future trajectories. The lower panel illustrates the contribution of four cross-track components. Reconstruction with the truncated basis is approximate.}
  \label{fig:representation-v4}
\end{figure*}

Conditional flow matching learns a transformation from a simple distribution to a conditional data distribution~\cite{lipman2023flow,liu2023flow}.
In this study, the target distribution consists of standardized trajectory coefficients conditioned on surveillance trajectory input $X$ and an inferred semantic instruction representation $Z$.

Let $u_\theta(\tilde{c}_\tau,\tau;X,Z)\in\mathbb R^{18}$ denote a learned conditional vector field, where $\tau\in[0,1]$ denotes flow time. $\tilde c_\tau$ is therefore the learned approximation of $c_\tau$.
A coefficient sample is generated by integrating the following ordinary differential equation (ODE):
\begin{equation}
  \frac{\mathrm d c(\tau)}{\mathrm d\tau}
  =u_\theta( c(\tau),\tau;X,Z),
  \qquad c(0)\sim\mathcal N(0,I_{18}).
  \label{eq:cfm-preliminary-ode}
\end{equation}

We define the training objective for this conditional flow-matching paradigm by first deriving the target flow field.
We start by transforming recorded trajectories $Y^\star$, following $c_1=E_X(Y^\star)$ while $c_0\sim\mathcal N(0, I_{18})$.
The linear interpolation gives
\begin{equation}
  c_\tau=(1-\tau) c_0+\tau c_1,
  \qquad
  \frac{\mathrm d c_\tau}{\mathrm d\tau}= c_1 - c_0.
  \label{eq:cfm-preliminary-path}
\end{equation}
The model learns this flow field using the regression objective
\begin{equation}
  \mathcal L_{\mathrm{CFM}}(\theta)
  =\mathbb E\left[
    \frac{1}{18}\left\|
      u_\theta(\tilde{c}_\tau,\tau;X,Z)-(c_1-c_0)
    \right\|_2^2
  \right].
  \label{eq:cfm-preliminary-loss}
\end{equation}
The expectation in \eqref{eq:cfm-preliminary-loss} is taken over training data, source noise, and sampled flow times, where $\tau=\operatorname{sigmoid}(\varepsilon)$ with $\varepsilon\sim\mathcal N(0,1)$ \cite{esser2024scaling}.
Training happens entirely in the principal coefficient space. 
Therefore, $\tilde c_{\tau+\Delta \tau} = \tilde c_\tau + u_\theta(c_\tau,\tau;X,Z)\Delta \tau$, using Euler ODE integration scheme. 
Note that flow time $\tau \in [0,1]$ indexes the transformation from noise to trajectory coefficients.
Finally, the corresponding trajectory is reconstructed as $\widehat Y=D_X(\tilde c(1))$.
In the following Section \ref{sec:method}, we describe how the conditional trajectory predictor implements the considered vector field $u_\theta$ and how a semantic belief model provides its inferred semantic instruction conditioning.

Figure~\ref{fig:representation-v4} illustrates the coefficient representation and its use in conditional trajectory generation.

% method
\section{Solution Methodology}
\label{sec:method}

\subsection{Overview of the proposed solution}
\label{sec:overview}

\begin{figure}[ht]
  \centering
  \ifvfourfigures
    \resizebox{\linewidth}{!}{\ifprerenderedfigures\includegraphics{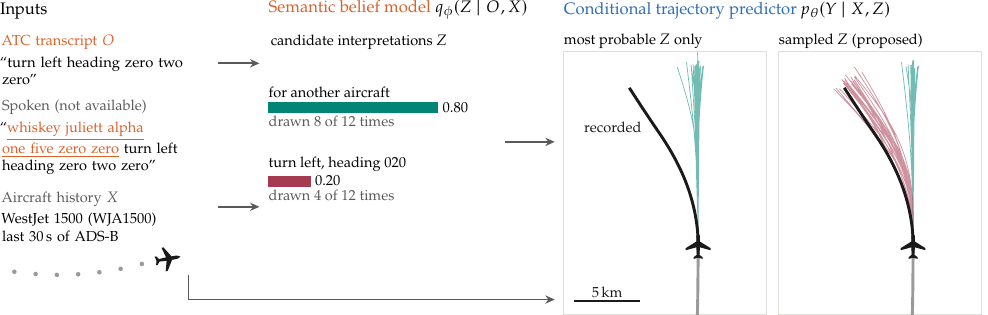}\else\input{figures/fig_overview_v4}\fi}
  \else
    \ifprerenderedfigures\includegraphics{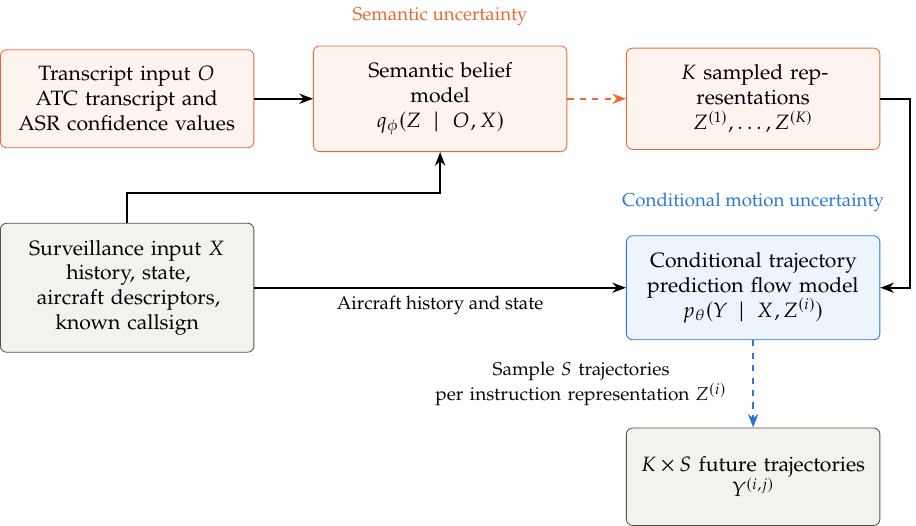}\else\input{figures/fig_method_overview_revised}\fi
  \fi
  \ifvfourfigures
  \caption{Prediction from an imperfect ATC transcript and surveillance history. The SBM assigns probabilities to instruction representations, and the CTP generates trajectories conditional on them. The illustrated example contrasts selecting the most probable interpretation with sampling alternatives. Colors distinguish interpretations and do not indicate correctness.}
  \else
  \caption{Overview of the proposed trajectory prediction framework. The semantic belief model uses the ATC transcript, available ASR confidence values, and historical surveillance data as input to sample $K$ plausible instruction representations. For each representation, the trajectory predictor, via conditional flow matching, generates $S$ possible future trajectories conditioned on that representation and the aircraft's observed history. The resulting $K\times S$ trajectories account for semantic uncertainty across instruction representations (orange) and conditional motion uncertainty within each representation (blue).}
  \fi
  \label{fig:overview}
\end{figure}

Our proposed framework implements the decomposition in \eqref{eq:factorization} by processing the inputs and available information for trajectory prediction through two learned models as shown in Fig. \ref{fig:overview}.
The semantic belief model (SBM) reads the ATC transcript produced by ASR, the ASR confidence values, and aircraft trajectory history as context to estimate $q_\phi(Z\mid O, X)$.
The conditional trajectory predictor (CTP) models future motion $p_\theta(Y\mid X, Z)$ via conditional flow matching given $X$ and a semantic instruction representation $Z$.
Sampling semantic instruction representations from the SBM and trajectories from the CTP propagates both semantic uncertainty and conditional motion uncertainty to the predicted positions. 

The structured semantic instruction representation $Z$ provides a supervised interface between the SBM and the CTP. 
The SBM learns to interpret imperfect ATC transcripts, while the CTP learns the relationship between the constructed instruction representation and future motion.
Both models can therefore be trained separately. 
This separation allows a controlled comparison between sampling semantic instruction alternatives and selecting just one to condition the CTP.

\subsection{Semantic belief model (SBM)}
\label{sec:sbm}

\begin{figure}[ht]
  \centering
  \resizebox{\textwidth}{!}{
  \ifvfourfigures\ifprerenderedfigures\includegraphics{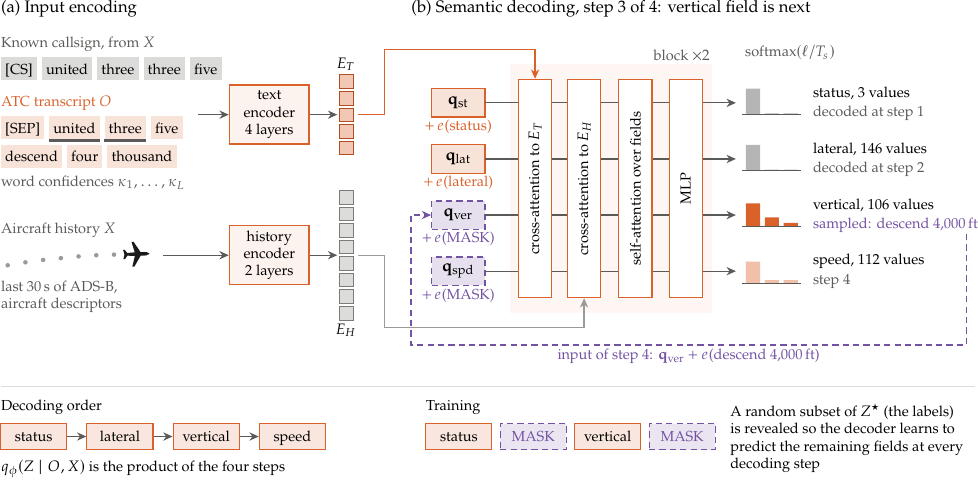}\else\input{figures/fig_sbm_v4}\fi\else\ifprerenderedfigures\includegraphics{figures/pdf/fig_sbm_v3.pdf}\else\input{figures/fig_sbm_v3}\fi\fi
  }
  \ifvfourfigures
  \caption{Semantic belief model. Transcript and surveillance encoders condition four field queries. The illustrated third decoding step predicts the vertical field after status and lateral content have been decoded. The lower inset shows random field revelation during training.}
  \else
  \caption{Semantic belief model $q_\phi(Z \mid O, X)$. Encoded transcript and surveillance tokens condition four semantic-field queries. Each query receives a learned embedding $e(\cdot)$ of its decoded value, or of \texttt{MASK} if its field is not yet decoded.
The example shows the third decoding step, with status and lateral values available and the vertical field sampled next. The sampled vertical field value then conditions the 4th step, which extracts the speed semantic instruction. 
Repeating this sampling gives the $K$ candidate instruction representations, and beam search gives the most probable instruction.
The inset shows training, in which a random subset of the semantic-label fields is revealed, and the remaining fields are predicted.}
  \fi
  \label{fig:sbm}
\end{figure}

\paragraph{Encoding the ATC transcript and trajectory history.}
The SBM combines transcript information with evidence about the target aircraft's identity and recent trajectory data. 
As illustrated in Fig. \ref{fig:sbm}, its text input concatenates a \texttt{[CS]} marker (for callsign prefix), the \emph{own-aircraft} callsign obtained from ADS-B, a \texttt{[SEP]} marker, and the ATC transcript.
Each token receives word, position, and \emph{source} embeddings.
A \emph{source} embedding is a learned token that identifies whether it belongs to the known callsign prefix or the transcript, analogous to the segment embeddings in \cite{devlin2019bert}. 
In fact, aided by the markers (\texttt{[CS]} and \texttt{[SEP]}), these \emph{source} embeddings allow the model to selectively attend to the callsign read from ADS-B and what the transcript indicates. 
A small multilayer perceptron embeds the ASR confidence value $\kappa$ of each transcribed word token, an indicator of whether that confidence value is available, and features identifying the known callsign prefix and its matches in the transcript. 
When $\kappa$ is unavailable, it is set to zero, and the availability indicator distinguishes this case from a reported confidence of zero.  
The callsign-match features mark the words at the start of the transcript that agree with the known callsign, and give the fraction of the callsign that is matched.
These features provide recipient evidence without treating an incomplete match as a definitive identification.
A four-layer transformer then encodes the resulting sequence into $E_T$.

% The trajectory history encoder divides the $30$ s of ADS-B data into six consecutive $5$ s patches.
% Each patch becomes a token, supplemented by one token for the aircraft's current state and another for aircraft descriptors (wake category, engine type and count).
% A two-layer transformer then processes the resulting eight tokens.
The trajectory history encoder represents the 30\,s of ADS-B data as a matrix $F \in \mathbb{R}^{30 \times 9}$, whose rows contain the normalized position, velocity, and acceleration of the target aircraft in its local frame at each second.
We divide $F$ into six consecutive 5\,s patches $F^{(1)}, \dots, F^{(6)} \in \mathbb{R}^{5 \times 9}$, and add one learned token for the current state and another for the aircraft descriptors:
\begin{equation}
\begin{aligned}
h_j &= W_{\mathrm{patch}}\,\mathrm{vec}\big(F^{(j)}\big) + b_{\mathrm{patch}} + e^{\mathrm{pos}}_j + e^{\mathrm{patch}}, \qquad j = 1, \dots, 6, \\
h_{\mathrm{now}} &= \mathrm{MLP}_{\mathrm{now}}\big([F_{30};\, s_X]\big) + e^{\mathrm{now}}, \\
h_{\mathrm{ac}} &= e^{\mathrm{wake}} + e^{\mathrm{engine}} + e^{\mathrm{count}} + e^{\mathrm{ac}}.
\end{aligned}
\label{eq:history-tokens}
\end{equation}
Here, $F_{30}$ is the most recent row of $F$, and $s_X \in \mathbb{R}^5$ contains the current altitude, the sine and cosine of the ground track, the ground speed, and the vertical rate.
The vectors $e^{\mathrm{wake}}$, $e^{\mathrm{engine}}$, and $e^{\mathrm{count}}$ embed the wake category, engine type, and number of engines, $e^{\mathrm{pos}}_j$ identifies the position of a patch, and $e^{\mathrm{patch}}$, $e^{\mathrm{now}}$, and $e^{\mathrm{ac}}$ identify the type of token.
A two-layer transformer then processes the eight tokens together,
\begin{equation}
E_H = \mathrm{Transformer}\big([h_{\mathrm{now}};\, h_{\mathrm{ac}};\, h_1;\, \dots;\, h_6]\big) \in \mathbb{R}^{8 \times d},
\label{eq:history-encoder}
\end{equation}
where $d$ is the token width.
The encoded history gives the semantic decoder access to recent motion when interpreting an incomplete or ambiguous ATC instruction.

\paragraph{Predicting dependent \emph{semantic instruction fields}.}
The decoder maintains one learned query for each of the four semantic fields defined in Section~\ref{sec:interpretation}. 
To each query is added either an available field-value embedding that has been decoded or a mask embedding otherwise. 
Two decoder blocks combine cross-attention to the encoded ATC transcript and trajectory history input data, self-attention among the field queries, and feed-forward transformations via multi-layer perceptrons (MLPs). 
Finally, as summarized in Table \ref{tab:slots}, separate categorical heads produce the semantic instruction field probabilities. 
For a field $a$ and the set $\mathcal{R}$ of available fields,
\begin{equation}
  q_\phi(z_a \mid z_{\mathcal{R}}, O, X) = \mathrm{softmax}\left(W_a \tilde{q}_a + b_a\right),
\end{equation}
where $\tilde{q}_a \in \mathbb{R}^d$ is the decoded query of field $a$, and $W_a$ and $b_a$ are learned.

At prediction time, the SBM $q_\phi$ decodes $(z_\mathrm{st}, z_\mathrm{lat}, z_\mathrm{ver}, z_\mathrm{spd})$ sequentially:
\begin{equation}
  q_\phi(Z\mid O,X)=\prod_{i=1}^{4}
  q_\phi(z_i\mid z_{<i},O,X),
  \label{eq:anyorder}
\end{equation}
where $z_i$ denotes the semantic field at position $i$ in the sequence, and $z_{<i}$ denotes its predecessors.
After sampling a field, its value becomes available to the decoder which can digest it through the queries' self-attention before the next field is sampled. 
This allows recipient status and previously inferred maneuver content to inform subsequent predictions. 
During inference, decoding also enforces consistency between recipient status and semantic motion-field content.
If the status indicates no motion instruction, all subsequent three motion fields are restricted to \texttt{None}.
Otherwise, at least one motion field must be nonempty. 
At each decoding step, probabilities are renormalized over the allowed values. 
Overall, these dependencies are, however, still learned from the training data. 
Therefore, guaranteeing that the inferred recipient or instruction is correct remains challenging.  

\subsection{Conditional trajectory predictor (CTP)}
\label{sec:ctp}

The CTP implements the conditional vector field $u_\theta(c_\tau, \tau; X, Z)$ introduced in Section~\ref{sec:cfm-preliminaries}. 
It generates the 18 standardized trajectory coefficients defined in Section~\ref{sec:pca-preliminaries}. 
The reconstruction map $D_X$ in Section~\ref{sec:pca-preliminaries} then converts these coefficients into future positions. 

\begin{figure}[t]
  \centering
  \resizebox{\textwidth}{!}{\ifvfourfigures\ifprerenderedfigures\includegraphics{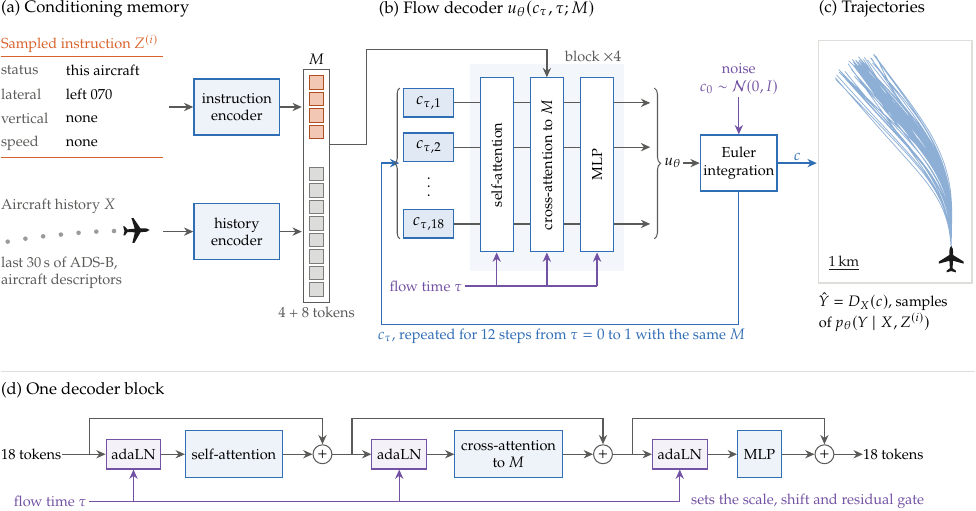}\else\input{figures/fig_ctp_v4}\fi\else\ifprerenderedfigures\includegraphics{figures/pdf/fig_ctp_v3.pdf}\else\input{figures/fig_ctp_v3}\fi\fi}
  \ifvfourfigures
  \caption{Conditional trajectory predictor. (a) History and instruction tokens form the conditioning memory. (b) The learned vector field transforms noise into trajectory coefficients through flow integration. (c) The map $D_X$ reconstructs future positions. (d) One flow-decoder block, conditioned on flow time $\tau$.}
  \else
  \caption{Conditional trajectory predictor $p_\theta(Y \mid X, Z)$. (1) History and instruction tokens form the conditioning memory $M$. (2) The learned vector field transforms Gaussian noise into 18 trajectory coefficients through ODE integration over flow time $\tau$. (3) The deterministic map $D_X$ reconstructs future positions. Independent noise draws produce $S$ trajectories under the same instruction representation. The bottom inset details one flow-decoder block.}
  \fi
  \label{fig:ctp}
\end{figure}

\paragraph{Encoding the conditioning information}
The CTP uses the same surveillance state history encoder architecture as the SBM, defined through Eqs.\eqref{eq:history-tokens} and \eqref{eq:history-encoder}, with separately trained parameters. We denote the resulting encoded history information as $H_X$. 
Moreover, as illustrated in Fig.~\ref{fig:ctp}, an instruction encoder maps the four semantic fields $Z$ from the SBM into four tokens, denoted as $H_Z$. 
The token of a motion field $a \in \{ z_\mathrm{lat}, z_\mathrm{ver}, z_\mathrm{spd} \}$, is encoded as
\begin{equation}
h_a = E_a(z_a) + e_a + \mathrm{MLP}_a\left(f_a(z_a, X)\right),
\end{equation}
where $E_a$ embeds the field value and $e_a$ identifies the field as a learned embedding.
The features $f_a$ contain the instructed value, its signed difference from the aircraft's current state, and, for altitude and speed, whether this difference agrees with the instructed direction.
$a=z_\mathrm{st}$ is only encoded through $E_a(\cdot)$ and $e_a$.

% Each of these tokens combines embeddings of its field identity and value. 
% The motion-field tokens (leaving aside the token that represents transmission status) also encode the instructed target value (for example, a heading degree) relative to the aircraft's current state. 
% This is because, for example, the same altitude target implies different required altitude changes for aircraft starting at different altitudes. 
% Additional indicators describe whether altitude and speed directions agree with the corresponding instructed value changes. 
% These features express the instructed change relative to the aircraft's current motion state. 
%% With these conditioning features, we want to model to understand these differences and make informed and explainable decisions. 

The eight history tokens and four instruction tokens form the conditioning memory
\begin{equation}
  M(X,Z)=[H_X;H_Z]\in\mathbb R^{12\times d},
  \label{eq:ctp-memory}
\end{equation}
where $d$ is the token width.
This memory is computed for each state history--semantic instruction representation pair and reused throughout a given prediction task. 

\paragraph{Learning the conditional vector field.}
The flow decoder represents each coefficient as a token with a learned component embedding. 
Four transformer blocks apply self-attention among coefficient tokens, cross-attention to $M(X, Z)$, and feed-forward transformations. 
Adaptive layer normalization conditions the blocks on flow time $\tau$. 
The output is an 18-dimensional vector field describing changes in the \emph{principal} coefficient space.

After ODE integration, $D_X$ deterministically reconstructs residual velocities, restores the current-motion baseline, and accumulates displacements over the prediction horizon. 
Flow integration therefore evolves a \emph{principal} coefficient sample over flow time $\tau$, whereas trajectory reconstruction accumulates aircraft motion over physical time $t$.

\subsection{Model training}
\label{sec:training}

The SBM and CTP require complementary supervision, i.e., training. 
The SBM learns to recover structured instruction content from an imperfect ATC transcript, while the CTP learns the future motion associated with an instruction representation and recent trajectory.
For this study, we construct ATC-like transcripts and semantic labels using recorded motion segments from real ADS-B data, then simulate transcription errors and confidence inputs analogous to speech recognition through ASR models. 
The text is generated directly, without synthesizing speech. 
This provides labeled examples for learning the semantic interface, while recorded future trajectories (or ADS-B data) supervise motion prediction. 
Section~\ref{sec:setup} describes how we construct this data and its assumptions.

\paragraph{Semantic instruction supervision.}
Each SBM training example contains surveillance data input $X$, an imperfect transcript $O$ with confidence values, and a semantic label $Z^\star$. 
The label records the instruction content as accurately as possible as if heard directly from an ATC operator prior to transcription. 
However, we assigned this label synthetically by examining the ADS-B trajectory data. See Section~\ref{sec:setup} for details. 

Training exposes the semantic decoder to different combinations of known instruction fields. 
For each data sample used during training, we randomly mask specific fields. 
The SBM decoder is then trained to predict the hidden values. 
Let $r$ be the number of revealed fields uniformly sampled from $\{0,1,2,3\}$ and $\mathcal R$ be the subset of size $r$ of fields that are unmasked.
The loss function is defined as
\begin{equation}
  \mathcal L_{\mathrm{SBM}}(\phi)
  =
  \mathbb E\left[
    \frac{4}{4-r}
    \sum_{a\notin\mathcal R}
    -\log q_\phi(z_a^\star\mid z_{\mathcal R}^\star,O,X)
  \right].
  \label{eq:sbm-loss}
\end{equation}
The expectation in \eqref{eq:sbm-loss} covers all training data and the random choice of unmasked semantic fields.
Furthermore, \eqref{eq:sbm-loss} equals, in expectation, the negative log-likelihood averaged over any semantic-field order \cite{hoogeboom2022autoregressive}.
To accommodate transcripts without recognizer confidence values, we hide the corresponding values for 30\% of the training data and mark them as unavailable. 

After training, the SBM parameters are frozen, and one positive temperature per semantic field is fitted on validation data. 
The temperatures rescale the categorical logits and are fitted by minimizing the joint negative log-likelihood in the prediction (inference) order as shown in Fig.~\ref{fig:sbm}. 
This adjusts the probabilities used for sampling, without guaranteeing calibration on new data. 

\paragraph{Conditional motion supervision.}
The CTP is trained separately on samples $(X, Z, Y^\star)$ containing surveillance data history, an assigned instruction representation, and the future trajectory to predict. 
The future is encoded as $c_1=E_X(Y^\star)$, and the model minimizes the conditional flow-matching objective in Eq.~\eqref{eq:cfm-preliminary-loss}.
Training the CTP therefore uses structured semantic representations directly, without passing through the SBM.
The training data also include semantic representations containing no motion instruction for the target aircraft, though the aircraft is indeed maneuvering.
This allows the CTP to learn that an absent instruction does not imply steady flight and to learn from past trajectories and data patterns. 
Appendix~\ref{app:hyper} lists the training settings.

\paragraph{Prediction by semantic and motion sampling.}
\label{sec:composition}
At inference, the SBM encodes the transcript and surveillance input once and draws $K$ semantic instructions $Z^{(i)}$, $i\in\{1, \dots,K\}$ using
Eq.~\eqref{eq:anyorder}.
For every $Z^{(i)}$, the CTP forms $M(X,Z^{(i)})$ and integrates
the conditional flow in Eq.~\eqref{eq:cfm-preliminary-ode} from $S$ independent Gaussian initial states.
The resulting coefficient samples are reconstructed as 
\begin{equation}
  Y^{(i,j)}=D_X(\tilde c^{(i,j)}),
  \qquad i=1,\ldots,K,\quad j=1,\ldots,S.
  \label{eq:composed-samples}
\end{equation}
By default, we use $K=12$, $S=6$, and 12 uniform Euler steps, thus generating 72 trajectories.
Each predicted trajectory receives equal empirical weight.
Therefore, we measure the contribution of a semantic instruction generated through the SBM by measuring how often it is sampled.  
Generated trajectories that share the same semantic ATC interpretation form a group whose structure is accounted for in evaluation.
On the other hand, by selecting the most probable interpretation of the SBM and generating trajectories under it, we can assess the value and trade-off of sampling, i.e., the effect of retaining semantic alternatives, and also how accurate the SBM can be in specific situations.

% data and experimental setup
\section{Datasets and Experimental Setup}
\label{sec:setup}

Our experiments examine when ATC transcripts improve trajectory prediction, whether retaining learned alternative semantic interpretations of imperfect transcripts helps, and how well the predicted uncertainty describes the future motion.  
We use synthetic transcripts to provide semantic labels for controlled comparisons. 
We then evaluate real transcribed ATC voice data to provide a complementary evaluation. 

\subsection{Synthetic training and evaluation data}
\label{sec:data}
\label{sec:synthetic}

We construct data samples from five days of OpenSky Network ADS-B reports~\cite{schafer2014opensky} covering the San Francisco Bay Area. 
Each trajectory data sample contains 30\,s of surveillance history and 60\,s of future motion, resampled at 1\,Hz.
We process history and future trajectory points separately to prevent future information from leaking into the model inputs. 
We exclude trajectory windows with insufficient coverage, gaps exceeding 4 s, or ground speeds below 50 kt.
We then assign the trajectory data samples to training, validation, and test subsets in about 80/10/10 proportions. 
The resulting dataset contains 418,615 training, 52,515 validation,
and 53,171 test trajectory windows.

\paragraph{Motion labels and prediction timing.}
We identify changes in lateral, vertical, and speed motion, and we construct instruction targets from the corresponding motion endpoints. 
Each derived instruction describes the motion, such as heading change, altitude assignment, and speed changes, that begins at the associated onset. 
Therefore, motion already underway is not automatically included. 
The instructed target values are mapped to the discrete representation introduced in Section \ref{sec:interpretation}.
These constructed instruction labels, though consistent with observed aircraft trajectory data, may not represent the instructions that were actually issued. 
Furthermore, ground track and ground speed in the ADS-B data serve as proxies for instructed heading and airspeed. 
Appendix \ref{app:data-examples} gives the detection thresholds used to detect maneuvers. 

For an instructed maneuver beginning at $t_{\mathrm{onset}}$,
we select three prediction origins according to
\[
  t_0=t_{\mathrm{onset}}-\delta,
  \qquad
  \delta\sim\mathcal U(-8,12)\ \mathrm{s}.
\]
Therefore, prediction can begin up to 12 s before the maneuver or 8 s after it starts.
Hence, each origin selects a different history and future window, without altering the trajectory itself. 
This exposes the predictor to different maneuver stages that we might associate with pilot response delays. 

We also augment the data with samples that are not associated with motion instructions, including steady flight. 
Thus, a synthetic transcript may request maintaining a state. 
However, an absent instruction on any motion axis (lateral, vertical, or speed) does not imply steady motion on that axis.

\ifvfourfigures
Figure~\ref{fig:construction-v4} illustrates the construction of maneuver examples.
\begin{figure}[tbp]
  \centering
  \resizebox{\linewidth}{!}{\ifprerenderedfigures\includegraphics{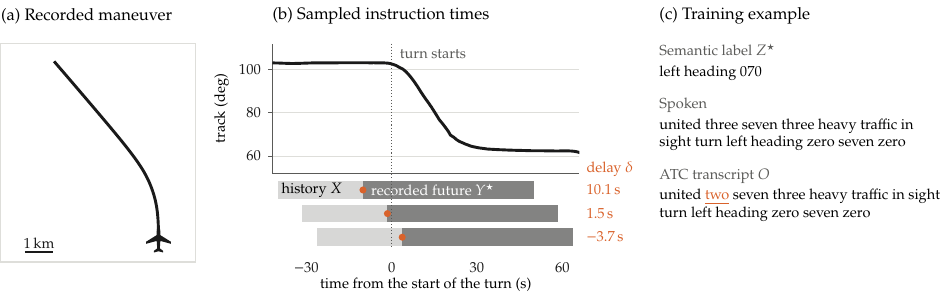}\else\input{figures/fig_construction_v4}\fi}
  \caption{Construction of synthetic maneuver examples from recorded motion. Different prediction origins select histories and futures around the same turn. The motion-derived label defines a clean synthetic transcript, which is then corrupted. The displayed ``spoken'' text is constructed, not recovered from a recording.}
  \label{fig:construction-v4}
\end{figure}
\fi

\paragraph{Transcripts and recognition uncertainty.}
We express the constructed instruction representations as clean ATC transcripts and retain their semantic labels $Z^\star$. 
We then simulate recognition errors by altering callsigns, instruction words, and target values. 
The text is generated directly without synthesizing speech. 

For each transcript, we select with equal probability one of three recognizer-based error profiles, derived from ATC-fine-tuned Whisper large-v3, medium, and turbo models. 
Errors and synthetic word-confidence values follow the selected profile. 
These profiles combine benchmark measurements with assumptions for sparsely observed errors. 
Therefore, they provide a controlled experimental setting, though not covering all errors in operational ATC recognition.
Appendix~\ref{app:data-examples} identifies the recognizers and the limits of these profiles.

The transcript mixture of data includes \emph{own-aircraft motion
instructions}, \emph{own-aircraft transmissions without a motion
instruction}, and \emph{other-aircraft transmissions}.
Other-aircraft examples therefore require the SBM to check recipient identity even when the instruction content is compatible with the target aircraft's motion.
\emph{Maintain} instructions, alternative phraseology, and callsign-contrast examples broaden the training conditions.

Synthetic confidence values provide reliability cues. 
During training, these values are hidden 30\% of the time, and an availability indicator distinguishes missing from reported confidence values. 

Overall, the main synthetic evaluation set selects about 5,000 test trajectory windows and available ATC transcript variants as described above. 
In fact, this yields 1,705 maneuver instruction transcripts for the target aircraft, 880 \emph{maintain} instructions, 2,352 \emph{own-aircraft transmission transcripts without
a motion instruction}, and 2,352 \emph{other-aircraft transmission transcripts}.

\subsection{Recorded ATC transcripts and surveillance data}
\label{sec:recorded_data}

To complement the controlled synthetic experiments, we use privately shared ATC recordings sourced from LiveATC.net~\cite{liveatc} and paired with ADS-B observations.
Airport A lies within the trajectory-training region, whereas
Airport B lies outside it.
Regional ATC-fine-tuned Whisper models produce the transcripts.
Part of these recordings was also used to train the speech recognizer, including 1,257 of the 1,851 heading, altitude, and speed instructions evaluated in Section~\ref{sec:res-real}.
We associate the transcripts with aircraft trajectory data using callsigns and nearby surveillance records.

Each data sample contains the transcript, 30\,s of surveillance
history, and 60\,s of observed future motion.
Prediction begins at the first surveillance timestamp at or
after the transmission ends.
These timestamps are four seconds apart, so the prediction
origin falls less than four seconds after the transmission.
Missing word-confidence values are marked as unavailable,
and instructed magnetic headings are converted to true headings.

Controller and pilot speech are identified from callsign placement, and controller transmissions are grouped by instruction content.
However, these assignments and the transcripts have not been independently verified against the audio.
Unlike the synthetic data, these recordings therefore provide no verified semantic labels.
They support evaluation of trajectory prediction from recorded transcripts, but not direct measurement of semantic accuracy.
The recorded-data experiment consequently assesses transfer to operational transcripts.

\subsection{Model comparisons and training}
\label{sec:baselines}
We compare predictors, i.e., trained model variants, to determine whether ATC transcripts improve on surveillance-only prediction and whether sampling multiple semantic instruction interpretations is more effective than selecting one.
We examine both questions using synthetic and recorded transcripts.
Additional experiments on synthetic data assess the choice of trajectory representation and prediction model.
All main comparisons use 30\,s of history to predict the next
60\,s, with 72 sampled trajectories per ATC transcript.

\paragraph{Contribution of transcript information.}
An \emph{ADS-B-only} predictor uses the same history encoder, trajectory representation, and flow decoder as the CTP, without transcript or instruction inputs. 
It is trained separately on trajectories whose prediction start times are sampled independently of maneuver onset. 
This provides a surveillance-only reference for assessing the additional information that ATC transcripts contribute. 

Two \emph{direct-transcript} predictors condition trajectory generation on encoded text without producing a structured instruction representation.
These models use the same transcript source, vocabulary, callsign features, and confidence values processing as the SBM. 
One is trained from scratch using a text encoder whose weights are randomly initialized.
The other starts with the trained SBM text encoder and then updates the weights during training. 
Overall, this evaluates the benefits of semantic pretraining versus retaining an explicit instruction interface.

\paragraph{Contribution of semantic alternatives.}
We use the same trained predictor to generate trajectories conditional on the SBM's most confident semantic interpretation, which is obtained via beam search. 
We refer to this model as \emph{most probable interpretation + CTP}. 
We evaluate it against the default model, i.e., the \emph{SBM sampling + CTP} predictor, at an equal trajectory sampling budget. 
Assuming a budget of 72 trajectories, \emph{most probable interpretation + CTP} just generates them, while the \emph{SBM sampling + CTP} predictor samples 12 semantic instruction interpretations and generates 6 trajectories each, totaling 72.

On synthetic data, \emph{semantic label + CTP} conditions the trajectory model on $Z^\star$. 
This measures the prediction error remaining when the constructed instruction is known and unambiguous. 

\paragraph{Trajectory representation and prediction settings.}
To test the trajectory representation chosen for this study, we replace the PCA basis with a sine basis of the same dimension and compare the conditional flow with a mixture-density model over the same predicted \emph{principal} coefficients.
The mixture-density model uses the same inputs and predicts
\begin{equation}
p(c \mid X, Z) = \sum_{m=1}^{8} w_m\, \mathcal{N}\left(c;\, \mu_m, \mathrm{diag}(\sigma_m^2)\right),
\end{equation}
where the weights $w_m$, means $\mu_m$, and standard deviations $\sigma_m$ depend on $(X, Z)$.

Further experiments examine confidence availability, semantic decoding constraints, and numerical ODE integration schemes. 
The default flow sampler uses Euler integration with 12 steps.

\paragraph{Training protocol.}
The SBM is trained using semantic labels, while the trajectory predictors are trained using ADS-B-processed aircraft motion. 
The direct-transcript predictors are trained on the same trajectory prediction objective as the CTP, either from random initialization or after initializing their text encoder from the SBM. 

Training budgets differ across model families. 
We therefore compare predictive performance under the specified training procedures, without claiming equal training cost. 
Appendix~\ref{app:hyper} reports the training steps, batch sizes, optimization settings, and checkpoint selection.
Each model is trained with one random seed. 

\subsection{Evaluation metrics and protocol}
\label{sec:metrics}
\label{sec:setup-calibration}

\paragraph{Prediction accuracy.}
We evaluate the predicted trajectory distribution using the
energy score (ES)~\cite{Gneiting_proper_scoring_prediction_estimation},
\begin{equation}
  \operatorname{ES}
  =
  \mathbb E\|Y-y\|_2
  -
  \frac{1}{2}\mathbb E\|Y-Y'\|_2,
  \label{eq:energy}
\end{equation}
where $y$ is the observed trajectory and $Y,Y'$ are independent samples from the predictive distribution.
The norm concatenates positions over the prediction horizon.
We report horizontal and vertical scores separately, in meters and feet.
Lower scores indicate better distributional prediction.
For the composed predictor, the pairwise term uses trajectories from independently sampled semantic groups to account for dependence within each group.

Average displacement error (ADE) and final displacement error (FDE) measure the horizontal error of the ensemble-mean trajectory, averaged over the horizon and evaluated at 60\,s, respectively.
We also report minADE$_6$, the lowest ADE among six sampled trajectories, to assess whether the ensemble contains a prediction close to the observed future.
For semantic sampling, these six trajectories come from independently sampled semantic groups.
Unlike ADE and FDE, minADE$_6$ selects a prediction using the observed future.
Energy scores (ESs) computed separately at each prediction time show how the benefit of transcript information changes with lead time.

\begin{figure}[tbp]
  \centering
  \resizebox{\linewidth}{!}{\ifprerenderedfigures\includegraphics{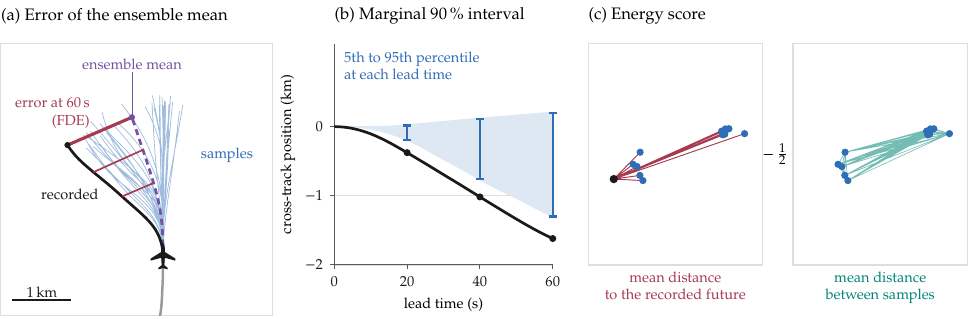}\else\input{figures/fig_metrics_v4}\fi}
  \caption{Illustration of prediction metrics. (a) Displacement errors compare the ensemble mean with the recorded future. (b) A marginal interval describes one position coordinate at each prediction time. (c) The energy score balances distance to the observation against distances among samples and endpoint positions illustrate the two terms, while the reported trajectory score uses the full horizon.}
  \label{fig:metrics-v4}
\end{figure}

Figure~\ref{fig:metrics-v4} illustrates the complementary roles of position error, marginal intervals, and distributional scoring.

\paragraph{Semantic accuracy and calibration.}
For the SBM, we measure the accuracy of its most confident interpretation and
the frequency with which $Z^\star$ appears among its 12 sampled representations.
We assess calibration by  comparing the probabilities assigned to interpretations with their observed frequencies of correctness.

For trajectory predictions, we assess whether predicted position intervals contain the observations at their stated frequencies.
For example, a calibrated 90\% interval should contain the observed position coordinate in approximately 90\% of cases.
We refer to this percentage as coverage.

\textbf{Motion and computation time.} 
We compare turn rates, vertical rates, and ground-speed changes in the predicted trajectories with those of the recorded trajectories.
This assesses whether the generated motion resembles observed motion, without establishing its physical feasibility.
We also measure the computation time for interpreting an ATC transcript and generating trajectories, and the generation time in batches.

\textbf{Statistical reporting.} 
We evaluate each trained model three times, using a different random seed to sample semantic ATC transcript interpretations and trajectories.
We average the three scores of each ATC transcript before comparing the predictors.
We then report 95\% confidence intervals, which describe how much a result could change with a different selection of test data.
They are obtained by bootstrapping: we resample the test data with replacement at least 2,000 times, recompute the result each time, and keep the central 95\% of the values.
When two predictors are compared, both are scored on the same resampled data.
We resample ATC transcripts for the synthetic data.
For the recorded data, we resample aircraft instead of individual ATC transcripts, because several transcripts often belong to the same aircraft and their prediction errors are related.
We call a difference between two predictors not clear (n.c.) when the scores are so close that it is difficult to establish a clear winner. 
Specifically, its 95\% confidence interval includes zero, which means that the test data do not show which predictor is better.

% results and limitations
\section{Results}
\label{sec:results}

We examine the contribution of ATC transcript information, the benefit of retaining multiple semantic interpretations, and the conditions under which these alternatives introduce prediction errors. 
We then assess calibration, motion variability, and computation before evaluating recorded ATC transcripts.
Scores are averaged over three prediction-sampling seeds. 

\subsection{Contribution of ATC transcript information}

ATC advisories, integrated into the trajectory prediction pipeline as transcripts, provide information about the aircraft's future motion that is not always fully determined by recent surveillance history.
Such a benefit is largest when the ATC advisory is an explicit maneuver instruction and even grows over the prediction horizon. 

In Table~\ref{tab:main-v4}, SBM sampling reduces the horizontal ES relative to ADS-B only by 33.5\% overall and 67.7\% on maneuver instructions.
The respective 95\% confidence intervals are [31.3,35.5]\% and [66.0,69.3]\%.
On maneuver instructions, ensemble-mean ADE decreases from 690\,m to 271\,m.
The ADS-B-only predictor is trained at arbitrary times along each flight, and not specifically before maneuvers.
Against a version trained on all prediction windows, including those that precede a maneuver, the reductions remain 29.5\% [27.4, 31.5] overall and 59.3\% [57.2, 61.3] on maneuver instructions.

\begin{table*}[htp]
\centering
\caption{
Prediction accuracy on the synthetic test set, averaged over three sampling seeds.
ES$_H$ and ES$_V$ are the horizontal and vertical energy scores, and ADE and minADE$_6$ are horizontal.
Maneuver instructions are those for the target aircraft, without maintain instructions.
Bold and underlining mark the best and second-best predictors, excluding the semantic label.
}
\label{tab:main-v4}
\resizebox{\linewidth}{!}{%
\scriptsize\setlength{\tabcolsep}{4pt}%
\begin{tabular}{@{}lrrrrrrrr@{}}
\toprule
 & \multicolumn{4}{c}{All ATC transcripts ($n=7{,}289$)} & \multicolumn{4}{c}{Maneuver instructions ($n=1{,}705$)}\\
\cmidrule(lr){2-5}\cmidrule(l){6-9}
Predictor & ES$_H$ (m) & ES$_V$ (ft) & ADE (m) & minADE$_6$ (m) & ES$_H$ (m) & ES$_V$ (ft) & ADE (m) & minADE$_6$ (m)\\
\midrule
ADS-B only & 2,537 & 745 & 310 & 205 & 5,861 & 1,081 & 690 & 475\\
Direct transcript, from scratch & 1,842 & 639 & 251 & 142 & 2,295 & 680 & 317 & 191\\
Direct transcript, SBM initialization & 1,744 & \textbf{635} & 234 & \underline{137} & \textbf{1,820} & \textbf{668} & \textbf{256} & \textbf{159}\\
Most probable interpretation + CTP & \underline{1,740} & 643 & \textbf{225} & 144 & 1,959 & 682 & \underline{269} & 171\\
SBM sampling + CTP & \textbf{1,688} & \underline{638} & \underline{228} & \textbf{135} & \underline{1,894} & \underline{674} & 271 & \underline{161}\\
\midrule
Semantic label + CTP & 1,562 & 628 & 207 & 129 & 1,725 & 658 & 245 & 151\\
\bottomrule
\end{tabular}}
\end{table*}

Compared with direct transcript conditioning, the explicit semantic interface offers a more selective advantage.
Sampling improves horizontal ES by 8.4\% overall against
a direct predictor trained from scratch and by 3.2\% against one initialized from the SBM encoder.
Against the latter, the benefit is concentrated in ATC transcripts for another aircraft, where ES improves by 13.7\%.
On own-aircraft maneuver instructions, however, sampling has a 4.1\% higher score.
The explicit interface therefore helps reject irrelevant motion content without uniformly improving prediction on relevant instructions.

\begin{figure*}[h]
  \centering
  \resizebox{\linewidth}{!}{\ifprerenderedfigures\includegraphics{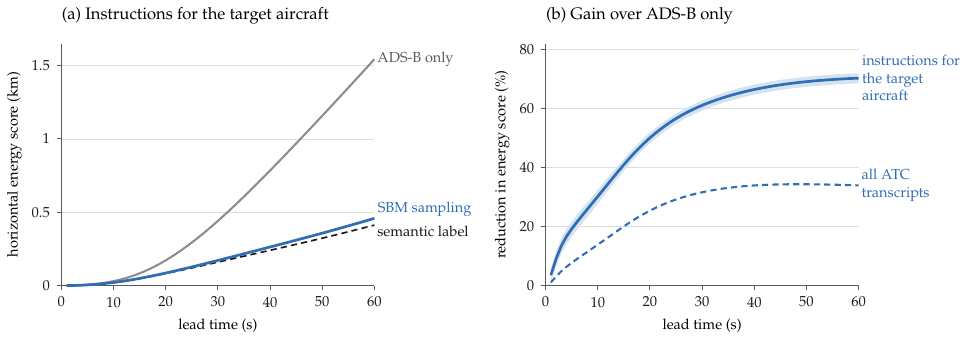}\else\input{figures/fig_horizon_v4}\fi}
  \caption{Horizontal energy score (ES) at each prediction time and
  its reduction with transcript conditioning.
  Shading denotes 95\% confidence intervals.
  These position-at-time scores differ from the whole-trajectory
  scores in Table~\ref{tab:main-v4}.}
  \label{fig:horizon-v4}
\end{figure*}

Fig.~\ref{fig:horizon-v4} shows that the benefit on using ATC transcripts grows with the prediction lead time.
On maneuver instructions, the scores improve by 30\% at 10\,s, 61\% at 30\,s, and 70\% at 60\,s.
The transcript becomes more consequential as alternative future paths separate.

\subsection{Benefit of retaining alternative interpretations}

Retaining alternative interpretations of an ATC transcript is most useful when the SBM is uncertain, or when its most probable interpretation is wrong.
When the most probable interpretation is correct, sampling increases the horizontal ES slightly, by 1.5\% [0.8, 2.3] on maneuver instructions.

\begin{figure*}[tbp]
  \centering
  \resizebox{\linewidth}{!}{\ifprerenderedfigures\includegraphics{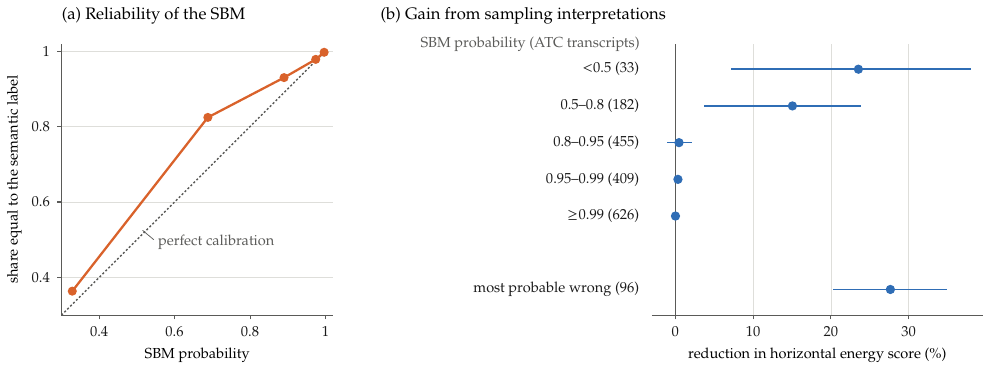}\else\input{figures/fig_conf_v4}\fi}
  \caption{Reliability of the most probable semantic interpretation
  and the benefit on retaining alternatives on own-aircraft
  maneuver instructions.
  The last row groups the examples whose most probable interpretation is wrong, and overlaps with the probability groups. Horizontal bars show 95\% confidence intervals.
  }
  \label{fig:confidence-v4}
\end{figure*}

Figure~\ref{fig:confidence-v4} groups the maneuver instructions by the probability of the most probable interpretation, so group sizes reflect how often the SBM is uncertain.
Within each group, both approaches are evaluated on the same ATC transcripts with 72 trajectories each.
Sampling reduces the horizontal ES by about 15 to 24\% when this probability is below 0.8, and changes it little above.
The lowest group contains only 33 ATC transcripts, and its gain is therefore less precisely estimated.
For the 96 maneuver instructions with a wrong most probable interpretation, sampling reduces the horizontal ES by 27.6\%.
Over all synthetic ATC transcripts, the most probable interpretation matches the semantic label in 96.7\% of cases, and the semantic label is among the 12 sampled interpretations in 99.1\%.
Sampling therefore often retains the correct interpretation when the most probable one is wrong.

Sampling improves the predicted distribution, but not its mean.
On maneuver instructions, it lowers the horizontal ES from 1,959\,m to 1,894\,m and minADE$_6$ from 171\,m to 161\,m, a reduction of 5.6\% [2.6, 8.8] as shown in Table~\ref{tab:main-v4}.
However, the ensemble-mean ADE is similar for the two approaches, at 271\,m with sampling and 269\,m with the most probable interpretation.
When the most probable interpretation is wrong, some sampled trajectories can still follow the correct one, while the mean averages over trajectories from different interpretations.

\begin{figure*}[p]
  \centering
  \resizebox{!}{0.70\textheight}{\ifprerenderedfigures\includegraphics{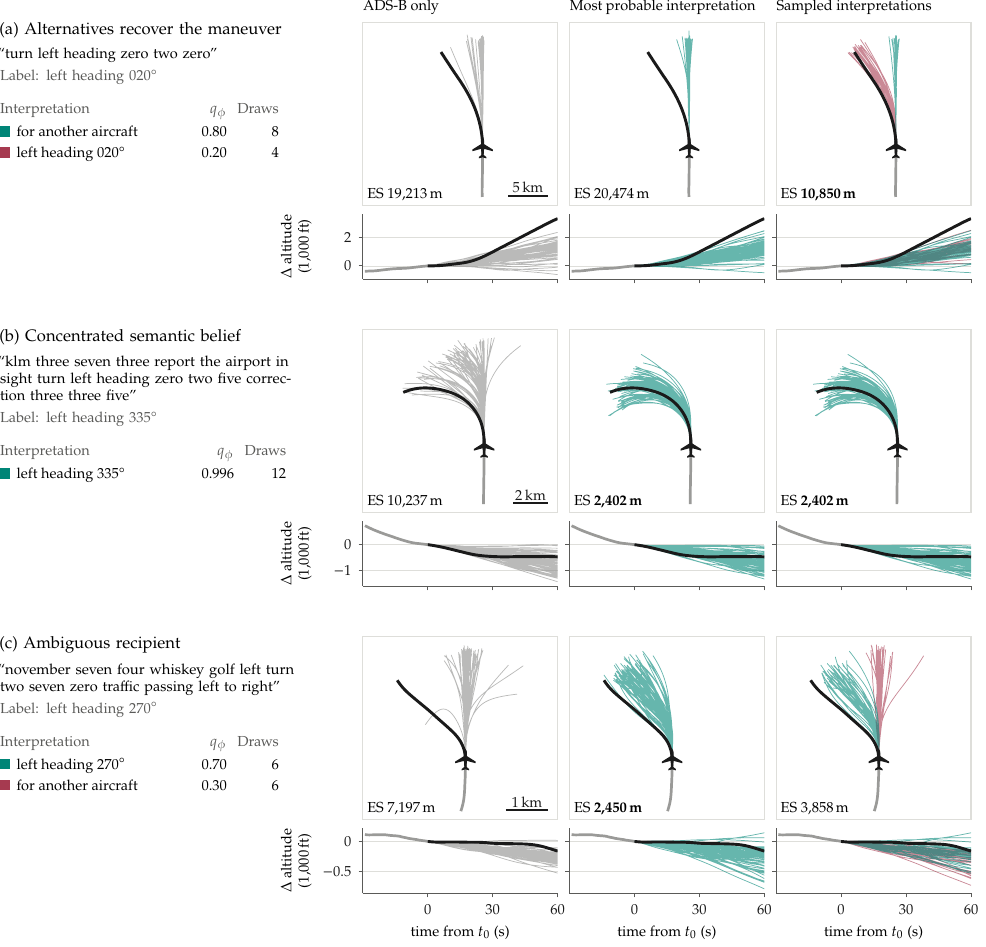}\else\input{figures/fig_cases_v4}\fi}
  \caption{Synthetic examples comparing surveillance-only
  prediction, the most probable interpretation, and semantic sampling.
  The displayed interpretations explain the resulting trajectory
  branches.
  Colors distinguish interpretations.}
  \label{fig:cases-v4}
\end{figure*}

Figure~\ref{fig:cases-v4} illustrates three outcomes.
Sampling from the SBM multiple semantic interpretations recovers a maneuver missed by the most probable (confident) representation in the first example (a).
In the second example (b), a concentrated semantic belief produces nearly identical predictions from sampling and selection.
In the third (c), recipient ambiguity introduces an incorrect trajectory branch.

\subsection{Recipient identification}
\label{sec:recipient-id}

\begin{table*}[htbp]
  \centering
  \caption{Recipient identification on the synthetic test set, and its effect on the horizontal energy score (ES).
  An ATC transcript is assigned to the target aircraft when the SBM gives that recipient a probability above 0.5, shown with 95\% confidence intervals.
  The loss is the increase in ES of sampling over the semantic label.
  Scores are averaged over three sampling seeds.}
  \label{tab:recipient-v4}
  \resizebox{\linewidth}{!}{%
  % Generated by scripts/synthetic/section_cd_tables.py from results/v3d (final models, three sampling seeds).
\scriptsize\setlength{\tabcolsep}{5pt}
\begin{tabular}{@{}lrrrrrr@{}}
\toprule
 & & Assigned to the & \multicolumn{3}{c}{Horizontal energy score (m)} & Share of\\
\cmidrule(lr){4-6}
ATC transcripts & $n$ & target aircraft (\%) & ADS-B only & Label + CTP & Sampling + CTP & the loss (\%)\\
\midrule
Maneuver instructions for the target aircraft & 1,705 & 98.8 [98.2, 99.2] & 5,861 & 1,725 & 1,894 & \\
\midrule
Instructions for another aircraft & 2,352 & 6.2 [5.3, 7.2] & 1,424 & 1,449 & 1,722 & 100\\
\quad callsign preserved & 1,212 & 2.4 [1.6, 3.3] & 1,442 & 1,465 & 1,586 & 23\\
\quad callsign partly lost & 828 & 9.2 [7.4, 11.2] & 1,466 & 1,488 & 1,900 & 53\\
\quad callsign lost & 312 & 13.5 [9.9, 17.6] & 1,241 & 1,286 & 1,780 & 24\\
\addlinespace
\multicolumn{7}{@{}l}{\itshape By number of the 12 sampled interpretations that instruct the target aircraft}\\
\quad none & 84\,\% &  & 1,364 & 1,403 & 1,403 & 0\\
\quad 1 to 3 & 7\,\% &  & 1,408 & 1,380 & 1,461 & 2\\
\quad 4 or more & 9\,\% &  & 2,000 & 1,942 & 4,924 & 98\\
\bottomrule
\end{tabular}

}
\end{table*}

Semantic uncertainty can also introduce incorrect motion into the prediction.
When an ATC transcript for another aircraft is interpreted as an instruction to the target aircraft, the predicted trajectories follow a maneuver that the target aircraft was never asked to perform.
We therefore examine how reliably the SBM identifies the recipient of an instruction, and what a mistake costs.

The SBM identifies the recipient mainly from the callsign.
On the synthetic test set, it assigns 98.8\% [98.2, 99.2] of the maneuver instructions for the target aircraft to that aircraft, as shown in Table \ref{tab:recipient-v4}.
Conversely, it wrongly assigns 6.2\% [5.3, 7.2] of the instructions for another aircraft to the target aircraft.
This error rate is 2.4\% when speech recognition preserves the callsign, and increases to 9.2\% when the callsign is partly lost and 13.5\% when it is lost entirely.

These few mistakes account for most of the cost.
On ATC transcripts for another aircraft, SBM sampling has a horizontal ES of 1,722\,m, compared with 1,424\,m for ADS-B only and 1,449\,m when the CTP is given the semantic label.
The loss therefore comes from the interpretation and not from the trajectory model.
It is also concentrated: the 9\% of these ATC transcripts for which at least four of the 12 sampled interpretations instruct the target aircraft account for 98\% of the loss.
Reliable callsign recognition is thus essential to benefit from ATC transcripts without degrading the prediction for aircraft that are not addressed.

\subsection{Trajectory accuracy, calibration, and computation}

\begin{table*}[htbp]
  \centering
  \caption{Flow matching and mixture-density prediction on the synthetic test set, averaged over three sampling seeds. Both use the same sampled interpretations and 72 trajectories. The reference is the nominal level for coverage, and the recorded trajectories for motion statistics. Sampling time is measured on an Apple M4 Pro laptop and excludes the SBM.
  }
  \label{tab:flow-mixture-v4}
  \resizebox{\linewidth}{!}{%
  \scriptsize\setlength{\tabcolsep}{5pt}%
% Generated by scripts/synthetic/section_cd_tables.py from results/v3d (final models, three sampling seeds).
\begin{tabular}{@{}lrrr@{}}
\toprule
 & Flow matching & Mixture density & Reference\\
\midrule
Horizontal energy score, all ATC transcripts (m) & 1,688 & 1,703 & \\
Horizontal energy score, maneuver instructions (m) & 1,894 & 1,929 & \\
Vertical energy score, all ATC transcripts (ft) & 638 & 644 & \\
\addlinespace
Coverage of the 50\,\% interval (\%) & 39.9 & 52.0 & 50\\
Coverage of the 90\,\% interval (\%) & 84.4 & 90.6 & 90\\
\addlinespace
Time with turn rate above 3$^\circ$/s (\%) & 3.1 & 3.1 & 4.0\\
Time with speed change above 2\,kt/s (\%) & 1.8 & 6.2 & 0.9\\
\addlinespace
Sampling time per ATC transcript, batch of 64 (ms) & 21.5 & 0.5 & \\
\bottomrule
\end{tabular}
}
\end{table*}

A lower prediction error does not guarantee that the predicted uncertainty is reliable.
We therefore compare flow matching with a mixture-density model that predicts the same principal coefficients, given the same sampled interpretations as indicated in Table~\ref{tab:flow-mixture-v4}.

\textbf{Accuracy and calibration.}
The two models have similar accuracy.
Flow matching lowers the horizontal ES by 1.8\% [0.1, 3.4] on maneuver instructions, while the difference over all ATC transcripts is not clear.
The mixture-density model is better calibrated.
Its 90\% prediction intervals contain the recorded position coordinate in 90.6\% of cases, compared with 84.4\% for flow matching, whose predictions are therefore too narrow.

\begin{figure*}[tbp]
  \centering
  \ifprerenderedfigures\includegraphics{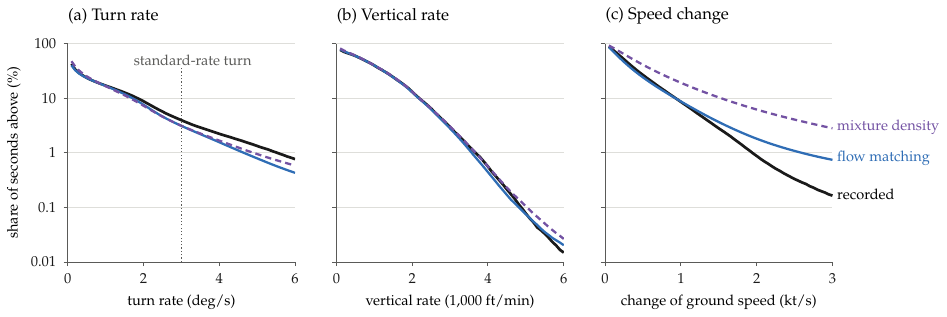}\else\input{figures/fig_kin_v4}\fi
  \caption{Predicted and recorded motion on the synthetic test set.
Each curve shows the percentage of time during which (a) the turn rate, (b) the vertical rate, and (c) the change of ground speed exceed a given value.}
  \label{fig:motion-v4}
\end{figure*}

\textbf{Smoothness of the predicted motion.}
Fig.~\ref{fig:motion-v4} compares the predicted motion with the recorded trajectories.
Both models closely follow the recorded turn rates and vertical rates, although they generate slightly fewer fast turns.
They differ mainly in speed changes, where flow matching generates smoother trajectories.
The ground speed changes by more than 2\,kt/s during 1.8\% of the predicted time, compared with 6.2\% for the mixture-density model and 0.9\% for the recorded trajectories.
Both models exceed a turn rate of 3$^\circ$/s about as often, at 3.1\% of the time, compared with 4.0\% in the recorded trajectories.
These statistics show that the predicted motion resembles recorded motion, but they do not establish that every trajectory can be flown. Moreover, ground speed depends on other factors that are not modeled here.

\textbf{Computation.}
The mixture-density model is faster, because it generates coefficients without integrating a flow.
In batches of 64 ATC transcripts, sampling 72 trajectories takes 0.5\,ms per transcript, compared with 21.5\,ms for flow matching.
For a single ATC transcript, interpretation by the SBM and flow sampling together take about 40\,ms on an Apple M4 Pro laptop, excluding speech recognition, which is short compared with the 60\,s prediction horizon.

\begin{figure*}[tp]
  \centering
  \ifprerenderedfigures\includegraphics{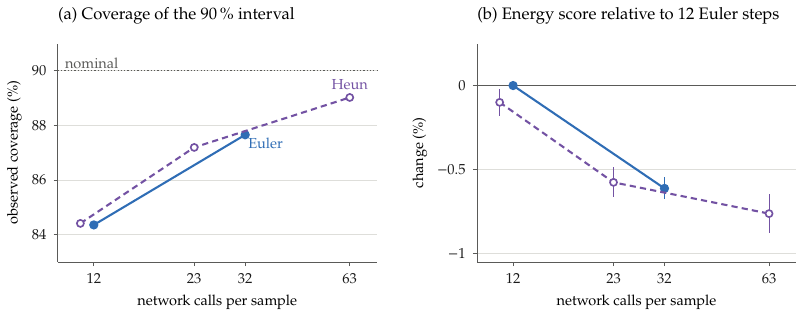}\else\input{figures/fig_sampler_v4}\fi
  \caption{Effect of the number of network calls used to generate each trajectory.
(a) Percentage of recorded positions inside the 90\% prediction interval, where the dotted line marks the ideal value.
(b) Change in horizontal ES relative to the default of 12 Euler steps, where lower is better and vertical bars show 95\% confidence intervals.
All settings use the same trained models.}
  \label{fig:sampler-v4}
\end{figure*}

Fig.~\ref{fig:sampler-v4} shows that part of the calibration gap comes from the numerical integration of the flow.
Increasing the number of network calls from 12 to 63 with Heun integration raises the coverage of the 90\% prediction intervals from 84.4\% to 89.0\% but lowers the ES by less than 1\%.
At about 12 calls, Euler and Heun integration perform almost identically, so the improvement comes from the additional computation rather than from the integration scheme.
We keep flow matching because its trajectories are smoother, and use 12 Euler steps to limit computation.
With this setting, the 90\% prediction intervals are slightly too narrow.
However, to assess how far, for example, an aircraft may deviate, more integration steps are preferable because they bring the coverage closer to 90\%.

\subsection{Sensitivity to modeling choices}

\begin{table*}[tp]
  \centering
  \caption{Sensitivity to modeling choices evaluated on the synthetic test set.
Changes refer to the horizontal ES. Coverage refers to the 90\% prediction intervals, and brackets show 95\% confidence intervals.
Scores are averaged over three sampling seeds.}
\resizebox{\linewidth}{!}{%
\scriptsize\setlength{\tabcolsep}{5pt}%
% Generated by scripts/synthetic/section_e_table.py from results/v3d (final models, three sampling seeds).
\begin{tabular}{@{}lrrrrrr@{}}
\toprule
 & \multicolumn{2}{c}{Maneuver instructions} & \multicolumn{4}{c}{All ATC transcripts}\\
\cmidrule(lr){2-3}\cmidrule(l){4-7}
 & Horizontal & Change & Horizontal & Change & Vertical & Coverage\\
Setting & score (m) & (\%) & score (m) & (\%) & score (ft) & (\%)\\
\midrule
Default & 1,894 &  & 1,688 &  & 638 & 84.4\\
\addlinespace
\multicolumn{7}{@{}l}{\itshape Word confidences missing at prediction time}\\
\quad trained for missing confidences (default) & 1,996 & $+$5.4 [$+$3.9, $+$7.0] & 1,726 & $+$2.2 [$+$1.5, $+$2.9] & 640 & 84.4\\
\quad not trained for missing confidences & 2,837 & $+$49.8 [$+$42.4, $+$57.7] & 1,922 & $+$13.9 [$+$11.7, $+$16.2] & 661 & 83.6\\
\addlinespace
\multicolumn{7}{@{}l}{\itshape Word confidences available}\\
\quad not trained for missing confidences & 1,887 & $-$0.3 [$-$1.7, $+$1.0] & 1,692 & $+$0.2 [$-$0.3, $+$0.8] & 638 & 84.3\\
\addlinespace
\multicolumn{7}{@{}l}{\itshape Other choices}\\
\quad no semantic decoding constraints & 1,894 & 0.0 [0.0, 0.0] & 1,688 & 0.0 [0.0, 0.0] & 638 & 84.4\\
\quad sine basis instead of PCA & 1,893 & 0.0 [$-$1.4, $+$1.4] & 1,692 & $+$0.2 [$-$0.5, $+$0.9] & 633 & 82.7\\
\bottomrule
\end{tabular}}

\label{tab:sensitivity-v4}
\end{table*}

We examine which of the design choices matter for the prediction in this study, by changing one at a time as shown in Table~\ref{tab:sensitivity-v4}. 

\textbf{Missing word confidences.}
The SBM uses the word confidences of the speech recognizer, but these are not always available, as in our recorded ATC transcripts.
We therefore hide the confidences in a portion of the training examples, and indicate to the SBM when they are missing.
With this training, hiding them at inference increases the horizontal ES by 5.4\% on maneuver instructions and 2.2\% over all ATC transcripts, which is not desirable.
Without it, the increases reach 49.8\% and 13.9\%, because the SBM treats every word as recognized with full confidence.
The most probable interpretation then matches the semantic label for only 81.4\% of the ATC transcripts, compared with 96.0\% with this training.
Preparing the model for missing confidences has no clear cost when they are available.
The vertical ES leads to the same conclusion, with smaller changes in altitude prediction scores.

\textbf{Trajectory representation and decoding constraints.}
The other two choices have little effect.
Replacing the principal components with a sine basis of the same dimension does not clearly change the ES, although its prediction intervals are slightly narrower, with a coverage of 82.7\% instead of 84.4\%. 
Thus, the benefit of the framework does not depend on this particular representation.
Removing the constraints that exclude incompatible semantic instruction fields does not change the score either, which suggests that the SBM has already learned which fields can occur together.
We keep the constraints because they guarantee a consistent interpretation.
They cannot, however, correct an interpretation that is consistent but assigned to the wrong recipient.
These comparisons use synthetic ATC transcripts with recorded aircraft motion, and we keep the recorded ATC transcripts for the final evaluation in Section~\ref{sec:res-real}.

\subsection{Prediction from recorded ATC transcripts}
\label{sec:res-real}

\begin{figure*}[htbp]
  \centering
  \resizebox{\linewidth}{!}{\ifprerenderedfigures\includegraphics{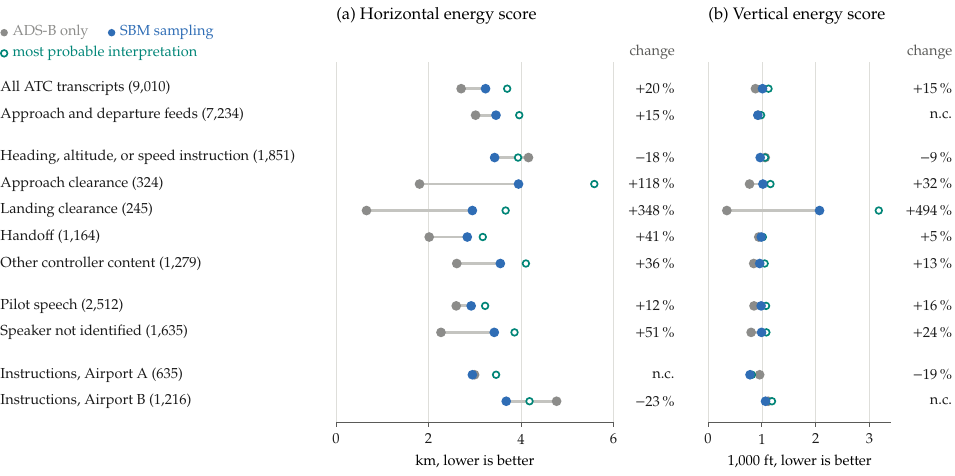}\else\input{figures/fig_recorded_v4}\fi}
  \caption{Prediction from recorded ATC transcripts, averaged over three sampling seeds.
  (a) Horizontal and (b) vertical energy score for each group, with the number of ATC transcripts in parentheses.
  The change compares SBM sampling with ADS-B only, where negative values are improvements and n.c. marks a difference that is not clear.
  The last two rows divide the heading, altitude, and speed instructions by airport.}
  \label{fig:recorded-v4}
\end{figure*}

We finally examine whether the benefits observed with synthesized ATC transcripts also apply to recorded ATC transcripts.
Unlike the synthetic ones, they contain operational phraseology and real speech recognition errors, and only 1,851 of the 9,010 are controller instructions on heading, altitude, or speed as indicated in Fig.~\ref{fig:recorded-v4}.

\textbf{Benefit on explicit instructions.}
ATC transcripts improve the prediction when the controller gives a heading, altitude, or speed instruction. 
In this case, SBM sampling improves the horizontal ES by 17.6\% [11.9, 22.7] and the vertical ES by 8.8\% [4.7, 12.7] relative to ADS-B only.
Retaining several semantic interpretations of the ATC transcript is essential to this result, because the most probable interpretation alone does not clearly improve on ADS-B only.
Sampling also outperforms the most probable interpretation in every group of Fig.~\ref{fig:recorded-v4}.
Over all recorded ATC transcripts, sampling lowers the horizontal ES by 12.6\% [11.6, 13.7] relative to using the most probable interpretation, compared with only 3.0\% on the synthetic test set.

\begin{figure*}[htp]
  \centering
  \ifprerenderedfigures\includegraphics{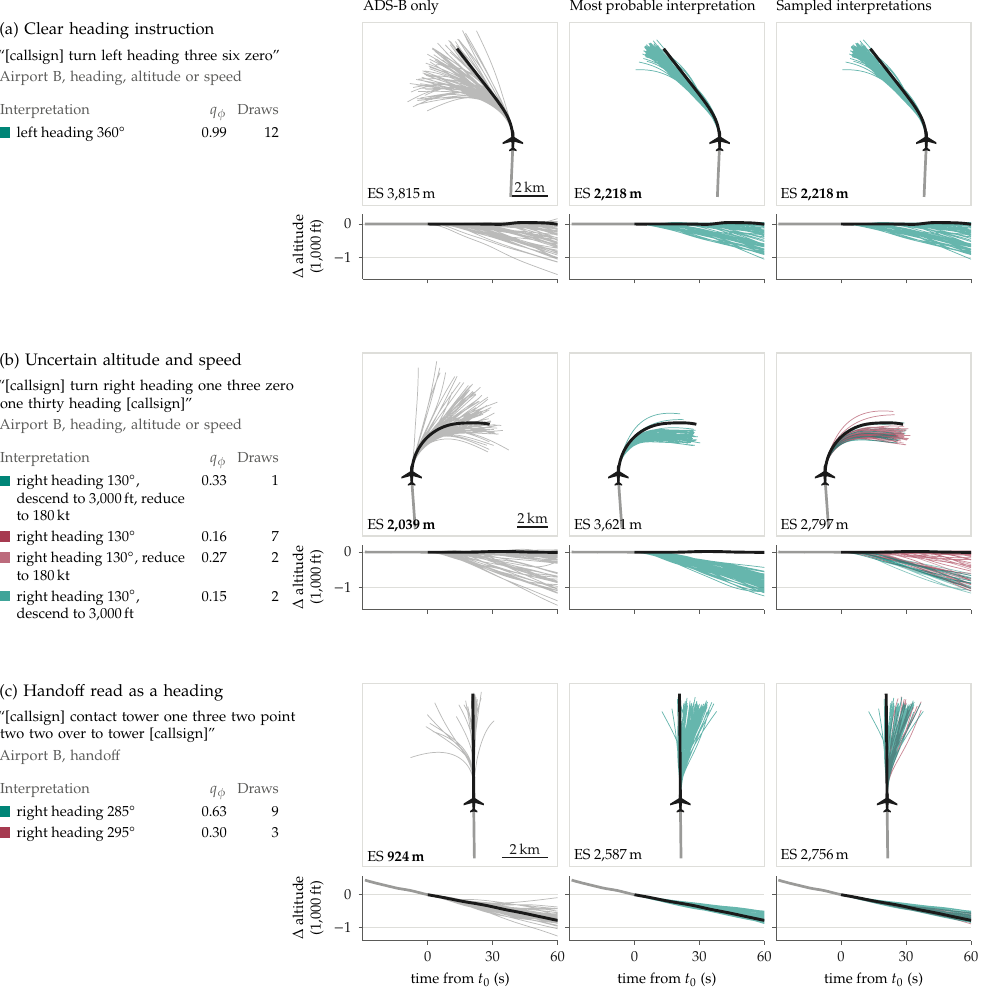}\else\input{figures/fig_cases_real_final_v4}\fi
  \caption{
  Prediction from three recorded ATC transcripts.
(a) A clear heading instruction improves the prediction.
(b) The heading is identified, but the altitude and speed are uncertain, and sampling improves on the most probable interpretation without reaching ADS-B only.
(c) A handoff is interpreted as a heading instruction, and ADS-B only is the most accurate.
Colors distinguish interpretations, and black lines show the recorded trajectory.
  }
  \label{fig:cases-real-v4}
\end{figure*}

\textbf{Loss on other content.}
Over all recorded ATC transcripts, however, SBM sampling is less accurate than ADS-B only, with a horizontal ES 19.5\% [15.9, 23.2] higher (lower is better).
The loss is largest for approach and landing clearances, which our instruction representation does not describe.
The SBM can then infer a maneuver that was never instructed.
In Fig.~\ref{fig:cases-real-v4}(c), for example, it interprets a handoff as a heading instruction, and the predicted trajectories turn while the aircraft continues straight.
Tower and ground feeds do not explain the loss alone, since it remains 14.6\% on approach and departure feeds.

\textbf{Variation across ATC recordings.}
The benefit on explicit instructions also varies between the tested ATC recordings, as shown by a secondary analysis made after the main evaluation.
At Airport B, which lies outside the region used to train the CTP, the horizontal ES decreases by 22.8\% [16.6, 28.4].
At Airport A, only the vertical ES clearly improves by 18.7\% [13.7, 23.3].

These results support the use of ATC transcripts when they contain an instruction that the framework represents. Moreover, they show the value of retaining several semantic interpretations of a given ATC transcript.
The results also show that conditioning on every ATC transcript can degrade the prediction, so an operational system should first determine whether a transcript is relevant to the motion of the target aircraft.
However, without verified semantic labels, we cannot separate the effects of speech recognition, recipient identification, and unrepresented content on the trained semantic belief model.

% conclusion
\section{Conclusions}
\label{sec:conclusion}

This study presents a generative framework for aircraft trajectory prediction with flow matching, conditioned on ADS-B history and ATC transcription through an explicit semantic belief.
The semantic belief model (SBM) assigns probabilities to structured instruction representations for the aircraft, and the conditional trajectory predictor (CTP) predicts the future trajectory conditioned on each representation.
Sampling from both models propagates semantic uncertainty together with conditional motion uncertainty during the generative process.
The framework also lets us supervise the two tasks separately and compare semantic interpretations using the same trajectory predictor.

On the synthetic test set, the framework reduces the horizontal energy score by 33.5\% relative to ADS-B-only prediction, and by 67.7\% on maneuver instructions.
It retains 87\% of the improvement obtained by conditioning the CTP on the semantic label, and 96\% on maneuver instructions.
It also outperforms the direct-transcript predictors over all ATC transcripts, although the one initialized from the SBM is slightly more accurate on maneuver instructions.
Retaining several interpretations helps most when the SBM is uncertain, or its most probable interpretation is wrong.

On recorded ATC transcripts, the framework reduces the horizontal energy score by 17.6\% on heading, altitude, and speed instructions, and also improves the vertical prediction.
This benefit does not extend to all recorded ATC transcripts, for which ADS-B-only prediction remains more accurate.
ATC transcripts are therefore valuable when they contain a relevant instruction, but can degrade the prediction when their content concerns another aircraft or is not represented by the framework.

Several limitations remain.
The prediction intervals are slightly too narrow and need further calibration for practical aviation operations.
Also, further evaluation is needed on recorded ATC voice communication data.  

In fact, a possible immediate follow-up is to record ATC transmissions with semantic labels assigned independently of the future trajectories.
Such data would support direct evaluation of semantic probabilities and distinguish transcript interpretation errors from motion-prediction errors.
Future work could also study the framework at the level of a full sector, with several candidate aircraft and realistic traffic, and examine how uncertainty in ATC transcript interpretation affects separation decisions.
This would complement studies of separation assurance under navigation uncertainty~\cite{zongo2026robust,zongo2026runtime}, and would require evaluating the effect of the predicted distributions on safety and operational performance.

\section*{Acknowledgments}
The authors used OpenAI ChatGPT/Codex and Anthropic Claude to assist with manuscript wording and organization, with code for data processing, model training, and analysis, and with the preparation of figures and tables. 
The authors reviewed and revised the resulting material and take responsibility for the manuscript's content, references, figures, and reported results.

\bibliography{references}

\clearpage
\appendix

\section*{Appendix}

\section{Model and training settings}
\label{app:hyper}

Table~\ref{tab:hyper} lists the settings of the models evaluated in this paper.
For each model, we keep the checkpoint with the best validation result, which is the negative log-likelihood of the semantic labels for the SBM and the sum of the horizontal and vertical energy scores, both in meters, for the trajectory predictors.

About half of the CTP training windows start at times chosen independently of maneuvers and are given a representation without a motion instruction, whether or not the aircraft maneuvers.
In 20\% of the maneuver windows, a \texttt{Maintain} instruction is added when the motion on another axis (lateral, vertical, or speed) is steady.

All models are trained on one NVIDIA RTX 5000 Ada Generation Laptop GPU with 16\,GB of memory.
The computation times in Section VI.D are measured on a MacBook Pro with an Apple M4 Pro chip and 24\,GB of memory.

\begin{table*}[htbp]
  \centering
  \caption{Model, training, and prediction settings.}
  \label{tab:hyper}
  \scriptsize\setlength{\tabcolsep}{5pt}%
% Settings read from the final checkpoints in runs/v3d. Data counts from data/v3/manifest.json.
\begin{tabular}{@{}ll@{}}
\toprule
Setting & Value\\
\midrule
\multicolumn{2}{@{}l}{\itshape Data}\\
\quad Trajectory windows, training / validation / test & 418,615 / 52,515 / 53,171\\
\quad Principal components, along-track / cross-track / vertical & 6 / 4 / 8\\
\addlinespace
\multicolumn{2}{@{}l}{\itshape All models}\\
\quad Token width, attention heads, dropout & 128, 4, 0.1\\
\quad History encoder & 2 transformer layers\\
\quad Optimizer & AdamW, weight decay 0.01, gradient norm clipped at 1\\
\quad Learning-rate schedule & linear warm-up, then cosine decay\\
\addlinespace
\multicolumn{2}{@{}l}{\itshape Semantic belief model (2.0 M parameters)}\\
\quad Text encoder, field decoder & 4 transformer layers, 2 blocks\\
\quad First stage: steps, batch size, learning rate, warm-up & 60,000, 512, $3\times10^{-4}$, 1,000\\
\quad Fine-tuning with handoffs: steps, batch size, learning rate, warm-up & 20,000, 512, $1\times10^{-4}$, 500\\
\addlinespace
\multicolumn{2}{@{}l}{\itshape Trajectory predictors}\\
\quad Flow decoder & 4 transformer blocks\\
\quad Batch size, learning rate, warm-up & 256, $3\times10^{-4}$, 1,000\\
\quad Weight averaging (exponential) & decay 0.999\\
\quad Steps: CTP, ADS-B only, sine basis, mixture density & 60,000\\
\quad Steps: direct-transcript predictors & 100,000\\
\quad Parameters: CTP / ADS-B only / direct transcript / mixture density & 2.2 / 2.1 / 2.9 / 0.9 M\\
\addlinespace
\multicolumn{2}{@{}l}{\itshape Prediction}\\
\quad Interpretations $K$, trajectories per interpretation $S$ & 12, 6\\
\quad Flow integration & 12 Euler steps\\
\bottomrule
\end{tabular}

\end{table*}

\section{Construction of the synthetic data}
\label{app:data-examples}

\textbf{Maneuver detection.} We smooth ground track, altitude, and ground speed over 11 ADS-B reports, and detect motion on each axis separately.
A turn, a climb or descent, and a speed change are detected when the corresponding rate exceeds 1$^\circ$/s, 2.5\,m/s, and 0.5\,m/s$^2$, respectively, and periods shorter than 15\,s are merged with their neighbors.
Slower turns are also included when the track changes by at least 30$^\circ$.
The onset is then moved back, by at most 8\,s, to the time at which the rate falls below a lower threshold.
Motions that start within 10\,s of each other form one instruction.
A change of ground speed alone is not used as an instruction, because it often results from a climb, a descent, or wind.

\textbf{Transcript errors and confidences.} The error profiles come from three ATC-fine-tuned Whisper models, namely a large-v3 model, a medium model, and a large-v3 turbo model fine-tuned on US ATC speech.
We measured their errors and word confidences on the one-hour ATCO2 set and on 250 ATCOSIM recordings.
The resulting synthetic word error rate is 3.7\%.
Three limits apply.
The first two models were trained on most of the ATCO2 recordings, so their error rates are probably optimistic.
The confidences of incorrect words are estimated from only a few transcripts with errors.
The callsign error rates were measured for one recognizer and are shared by all three.

\textbf{Training mixture.} Training batches of the SBM contain 40\% maneuver instructions for the target aircraft, 20\% ATC transcripts for the target aircraft without a motion instruction, 30\% ATC transcripts for other aircraft, and 10\% Maintain instructions.
In half of the transcripts for other aircraft, an instruction that matches the motion of the target aircraft is given to another callsign, so the SBM must rely on the callsign.

\end{document}